\documentclass[10pt,twocolumn,letterpaper]{article}

\usepackage[pagenumbers]{cvpr}

\usepackage{bm}
\usepackage{float}
\usepackage{stfloats}
\usepackage{multirow}
\usepackage{makecell}
\usepackage{colortbl}
\usepackage{algorithm}
\usepackage{algpseudocode}
\usepackage{marvosym}

\let\amsEqref\eqref
\usepackage{amsmath,amsfonts,bm}

\def\eqref#1{equation~\ref{#1}}
\def\1{\bm{1}}

\DeclareMathAlphabet{\mathsfit}{\encodingdefault}{\sfdefault}{m}{sl}
\SetMathAlphabet{\mathsfit}{bold}{\encodingdefault}{\sfdefault}{bx}{n}

\let\eqref\amsEqref

\newtheorem{proposition}{Proposition}

\newcommand{\method}{R$^3$-OPD\xspace}
\newcommand{\codeurl}{https://github.com/Pureeeee/R3-OPD}
\definecolor{mathhdr}{HTML}{E1E3FA}
\definecolor{vishdr}{HTML}{FBE7D6}
\definecolor{avggray}{HTML}{EFEFEF}
\definecolor{bestgreen}{HTML}{D6F5DC}
\definecolor{gaindarkgreen}{HTML}{188038}

\definecolor{cvprblue}{rgb}{0.21,0.49,0.74}
\definecolor{bannerrule}{HTML}{C6D4E6}
\definecolor{affilgray}{HTML}{2D3748}
\definecolor{emailgray}{HTML}{4A5568}
\usepackage[breaklinks,colorlinks,allcolors=cvprblue]{hyperref}
\hypersetup{
  pdftitle={One Rollout Is Enough: Offline On-Policy Distillation for Vision-Language Models},
  pdfauthor={Chunze Yang, Yutong Luo, Qidong Liu, Jiaqi Wang, Yongqi Liang, Jiusong Ge, Lei Wu, Di Zhang, Jiashuai Liu, Ni Zhang, Zeyu Gao, Xian Wu, Chen Li}
}

\renewcommand{\cvprtopbanner}{%
  \noindent
  \begin{minipage}[c]{0.49\textwidth}
    \raggedright
    \includegraphics[height=0.90cm]{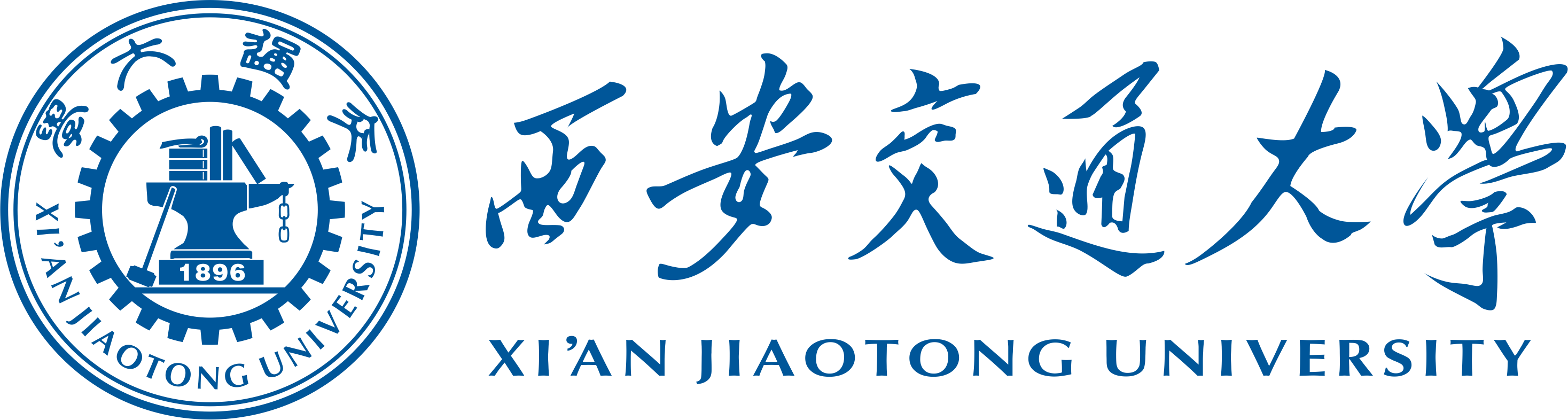}%
  \end{minipage}\hfill
  \begin{minipage}[c]{0.49\textwidth}
    \raggedleft
    \includegraphics[height=0.84cm]{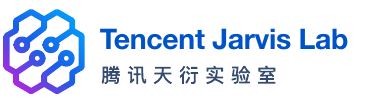}%
  \end{minipage}\par
  \vspace{5pt}%
  {\color{bannerrule}\hrule height 0.65pt}%
  \vspace{11pt}%
}

\title{One Rollout Is Enough: Offline On-Policy Distillation for \\ Vision-Language Models}

\author{%
  {\fontsize{10.4}{13}\selectfont\bfseries
    Chunze Yang$^{1,2}$\quad
    Yutong Luo$^{1}$\quad
    Qidong Liu$^{1,\text{\Letter}}$\quad
    Jiaqi Wang$^{2}$\quad
    Yongqi Liang$^{1}$\quad
    Jiusong Ge$^{1}$
  }\\[2pt]
  {\fontsize{10.4}{13}\selectfont\bfseries
    Lei Wu$^{1}$\quad
    Di Zhang$^{1}$\quad
    Jiashuai Liu$^{1}$\quad
    Ni Zhang$^{1}$\quad
    Zeyu Gao$^{3}$\quad
    Xian Wu$^{2,\text{\Letter}}$\quad
    Chen Li$^{4,1,\text{\Letter}}$
  }\\[5pt]
  {\fontsize{9.3}{11.5}\selectfont\color{affilgray}
    $^{1}$School of Computer Science and Technology, Xi'an Jiaotong University\quad
    $^{2}$Tencent Jarvis Lab
  }\\[1pt]
  {\fontsize{9.3}{11.5}\selectfont\color{affilgray}
    $^{3}$University of Cambridge\quad
    $^{4}$Institute of Intelligent Medicine, Chinese Academy of Medical Sciences
  }\\[4pt]
  {\fontsize{8.0}{10}\selectfont\color{emailgray}\ttfamily
    \{pureeeee, 13626186206lyt, LYQi, JiusongGe, 2216113083, dzhang, ljs1007599414\}@stu.xjtu.edu.cn
  }\\[0.5pt]
  {\fontsize{8.0}{10}\selectfont\color{emailgray}\ttfamily
    \{liuqidong, nizhang, cli\}@xjtu.edu.cn\quad
    \{jackjqqwang, kevinxwu\}@tencent.com\quad
    zg323@cam.ac.uk
  }\\[4.5pt]
  {\fontsize{9.2}{11}\selectfont
    \raisebox{-0.18em}{\includegraphics[height=0.98em]{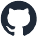}}\;\textbf{Code:}\;\href{\codeurl}{\texttt{\codeurl}}
  }
}

\begin{document}
\maketitle
\begingroup
\renewcommand{\thefootnote}{\text{\Letter}}%
\footnotetext[1]{Corresponding authors: Qidong Liu, Xian Wu, and Chen Li.}%
\endgroup
\setcounter{footnote}{0}

\begin{sloppypar}

\begin{abstract}
On-policy distillation (OPD) improves small vision-language models (VLMs) on multimodal reasoning by scoring student-generated rollouts, and visual OPD methods further contrast original and degraded views to upweight visually critical tokens.
However, both paradigms regenerate and score complete reasoning chains online at every step, making autoregressive rollout generation a major training bottleneck.
Moving OPD offline by caching initial-student rollouts once eliminates repeated generation, but removes the online resampling required by scalar visual reweighting.
Without resampling, suppressing a cached visual mistake shifts freed probability toward the student's own runner-up error, whereas caching full vocabulary distributions everywhere is storage-prohibitive.
We introduce \textbf{\method}, a one-rollout offline OPD framework built on the insight that one rollout already aligns on-policy prefixes, so explicitly redirecting only sparse visually sensitive tokens replaces online resampling.
Given one cached rollout per input, \textbf{Reread} runs a training-free counterfactual pass with amplified image attention to locate lexical positions with the largest full-distribution shift; \textbf{Redirect} compresses the rereading distribution at those positions into a six-event target specifying explicit visual alternatives; and \textbf{Reuse} unloads the teacher to train the student offline across epochs with zero inference overhead.
Across ten math reasoning and visual understanding benchmarks and 4B--32B teachers, \method achieves the highest accuracy on every benchmark while cutting training GPU hours by $10.5\times$--$11.7\times$ over online visual OPD.
Code is available at {\normalfont\small\url{\codeurl}}.
\end{abstract}

\section{Introduction}
\label{sec:intro}

Small vision-language models (VLMs) are essential for low-latency and on-device deployment, yet they lag substantially behind larger VLMs on multimodal reasoning tasks such as geometry, scientific diagrams, and visual mathematics~\cite{qwen3vl,lu2024mathvista,zhang2024mathverse}.
Knowledge distillation is the primary route to close this gap~\cite{gu2024minillm,cai2025llavakd}.
Conventional off-policy distillation~\cite{cai2025llavakd}, including supervised fine-tuning (SFT) on teacher chains of thought and token-level knowledge distillation (KD), trains the student on prefixes written by the teacher, whereas at inference the student must continue from prefixes it generates itself.
Thus, a clear gap arises between training and inference (\ie, exposure bias~\cite{agarwal2024gkd}): a single early mistake pushes generation into states unseen during training, causing errors to compound.

\begin{figure}[t]
  \centering
  \includegraphics[width=\linewidth]{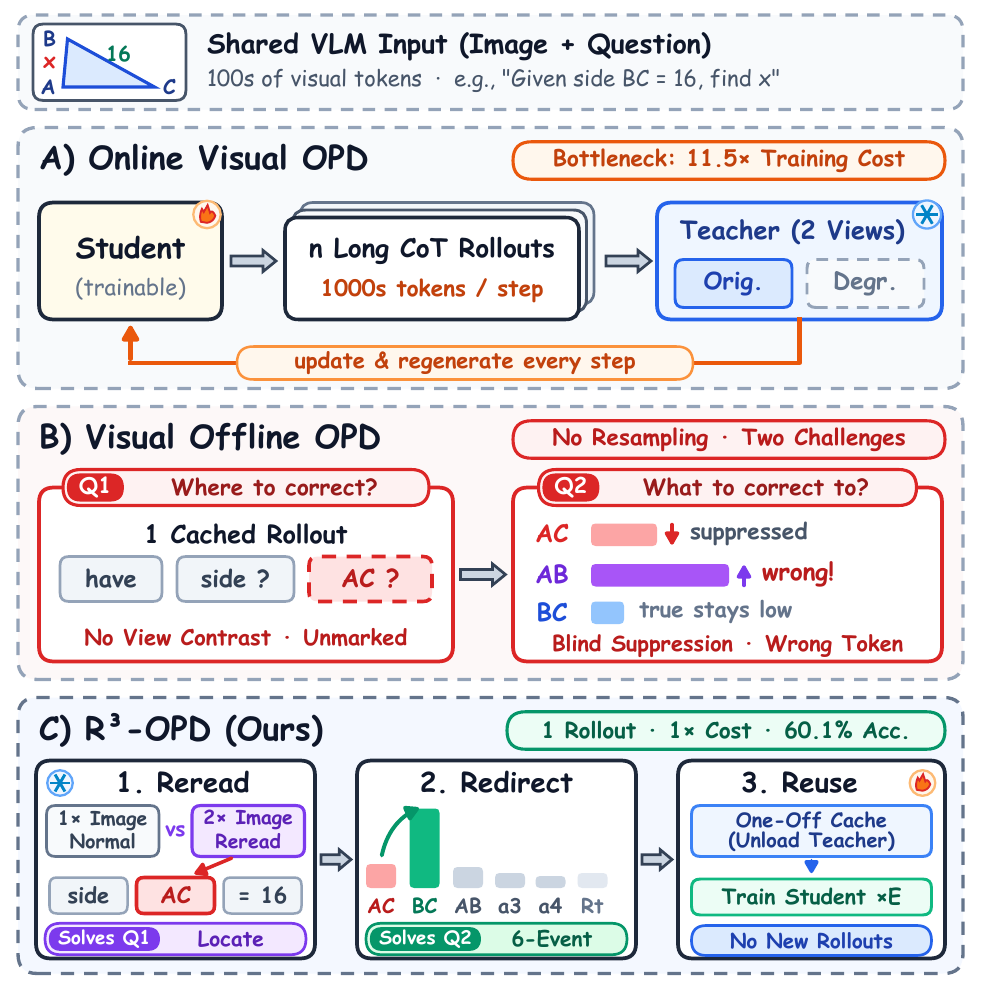}
  \caption{\textbf{Comparison of VLM on-policy distillation paradigms:} online visual OPD (A), visual offline OPD with scalar reweighting (B), and our one-rollout \method (C).}
  \label{fig:teaser_paradigm}
\end{figure}

\begin{figure}[t]
  \centering
  \includegraphics[width=\linewidth]{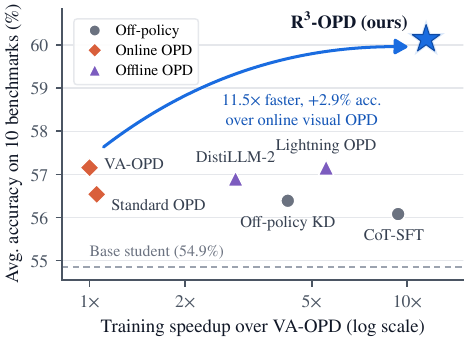}
  \caption{\textbf{Accuracy versus training speedup} across ten multimodal benchmarks (Qwen3-VL-8B $\rightarrow$ 2B on H20 GPUs; $n=4$ for online OPD).}
  \label{fig:teaser_speedup}
\end{figure}

On-policy distillation (OPD)~\cite{agarwal2024gkd,gu2024minillm,lu2025onpolicy} removes this prefix mismatch by letting the teacher score rollouts sampled directly from the student.
When extending OPD to VLMs, multimodal reasoning errors concentrate on a sparse set of image-dependent tokens rather than routine algebraic or formatting steps.
Recent \emph{visual OPD} methods, including VA-OPD~\cite{liu2026vaopd}, Vision-OPD~\cite{yuan2026visionopd}, and OPD-V~\cite{aniri2026opdv}, therefore contrast original and degraded image views to upweight visually critical tokens, improving substantially over standard OPD (Fig.~\ref{fig:teaser_paradigm}(A)).
Yet both standard and visual OPD regenerate complete reasoning chains from the evolving student at every training step and query the teacher online on every rollout.
Furthermore, in VLMs, this online sampling loop becomes a severe training-time bottleneck, as each input carries hundreds of visual tokens and multimodal chains of thought span thousands of tokens, requiring over $11\times$ our end-to-end training GPU hours on H20 GPUs (Fig.~\ref{fig:teaser_speedup}).

To eliminate repeated generation, recent studies on text-only language models have begun exploring \emph{offline on-policy distillation (offline OPD)}~\cite{ko2024distillm,ko2025distillm2,wu2026lightningopd}.
These methods sample rollouts ahead of time, cache teacher scores, and reuse them across epochs, yet remain unexplored for VLMs.
However, because raw initial-student rollouts freeze mistakes, existing offline OPD still refreshes rollouts across epochs~\cite{ko2025distillm2} or requires a costly teacher CoT-SFT warm-up~\cite{wu2026lightningopd}, running $2\times$ to $4\times$ slower than single-rollout caching on VLMs (Fig.~\ref{fig:teaser_speedup}) while treating all tokens uniformly.
Achieving true single-rollout efficiency thus requires moving to \emph{visual offline OPD} directly on one raw cached rollout.
Yet simply applying scalar visual token reweighting offline brings minimal gain (Fig.~\ref{fig:teaser_paradigm}(B)) and exposes two challenges.
(i) \textbf{Locating where to correct without online view contrast.}
On fixed student prefixes, most positions are routine reasoning steps whose top predictions stay stable across training, whereas errors concentrate on a few unlabeled, image-dependent tokens (\eg, \texttt{AC} in Fig.~\ref{fig:teaser_paradigm}(B)).
In offline OPD, localization must succeed in a single pass without corrupting the visual input.
(ii) \textbf{Specifying what to correct to without resampling.}
On a fixed rollout, the student never resamples: increasing the weight on a wrong token (\texttt{AC}) only suppresses its probability, while the freed probability flows along the student's own prior toward its next-preferred token, often another visual mistake (\eg, \texttt{AB} rather than \texttt{BC} in Fig.~\ref{fig:teaser_paradigm}(B); Sec.~\ref{sec:prelim}).
Meanwhile, caching full teacher distributions across a large vocabulary at millions of positions is storage-prohibitive.

To address these challenges, we start from a key insight: what OPD genuinely requires from student sampling is \emph{on-policy prefix alignment}, training the student on states it actually produces, rather than blind multi-sample trial and error to stumble upon the right visual token.
Specifically, once a single rollout is sampled from the initial student, its prefixes already match the student's own generation states.
If its few image-dependent positions are then identified and given an explicit teacher target specifying where probability mass should move, one rollout per input is enough and delivers cleaner, more direct supervision than repeated online resampling.
Crucially, the two remedies enable each other: isolating a small fraction of visually sensitive positions makes storing explicit candidate distributions lightweight, while explicit candidate targets eliminate the need for online exploration, making \textbf{one-rollout distillation} practical.
We structure this one-rollout paradigm around three steps (Fig.~\ref{fig:teaser_paradigm}(C)): \textbf{Reread} to locate visually sensitive positions, \textbf{Redirect} to supply compact candidate targets there, and \textbf{Reuse} to train the student across epochs on the cache.

In this paper, we instantiate this paradigm as \method.
Given a single rollout sampled per input from the initial student, \textbf{Reread} performs one training-free counterfactual pass in which the teacher attends twice to the intact image keys and values, selecting the lexical positions where the teacher's full next-token distribution shifts most.
At only these selected positions, \textbf{Redirect} compresses the rereading distribution into a compact six-event target, covering the generated token, the top four rereading alternatives, and the residual vocabulary mass, while unselected positions retain scalar normal-pass teacher scores.
Finally, \textbf{Reuse} caches everything once, unloads the teacher, and trains the student offline across epochs with a forward KL objective at selected positions and the ordinary OPD loss elsewhere; at inference, the student answers alone.

Our contributions are three-fold:
\begin{itemize}
  \item We present the first study of offline OPD for VLMs, reveal why scalar visual reweighting fails without online resampling, and propose the Reread--Redirect--Reuse paradigm for one-rollout distillation.
  \item We instantiate this paradigm as \method, pairing a training-free image-rereading probe over full-distribution shifts with a compact six-event redirection objective on a single cached rollout at zero deployment overhead.
  \item Extensive experiments across ten math reasoning and visual understanding benchmarks and teacher scales from 4B to 32B demonstrate that \method consistently outperforms off-policy, online, and offline OPD baselines while reducing training GPU hours by over $10\times$ (up to $11.7\times$) compared with online visual OPD and $2.1\times$--$4.0\times$ compared with existing offline OPD.
\end{itemize}

\section{Preliminaries}
\label{sec:prelim}

\begin{figure*}[t]
  \centering
  \includegraphics[width=\textwidth]{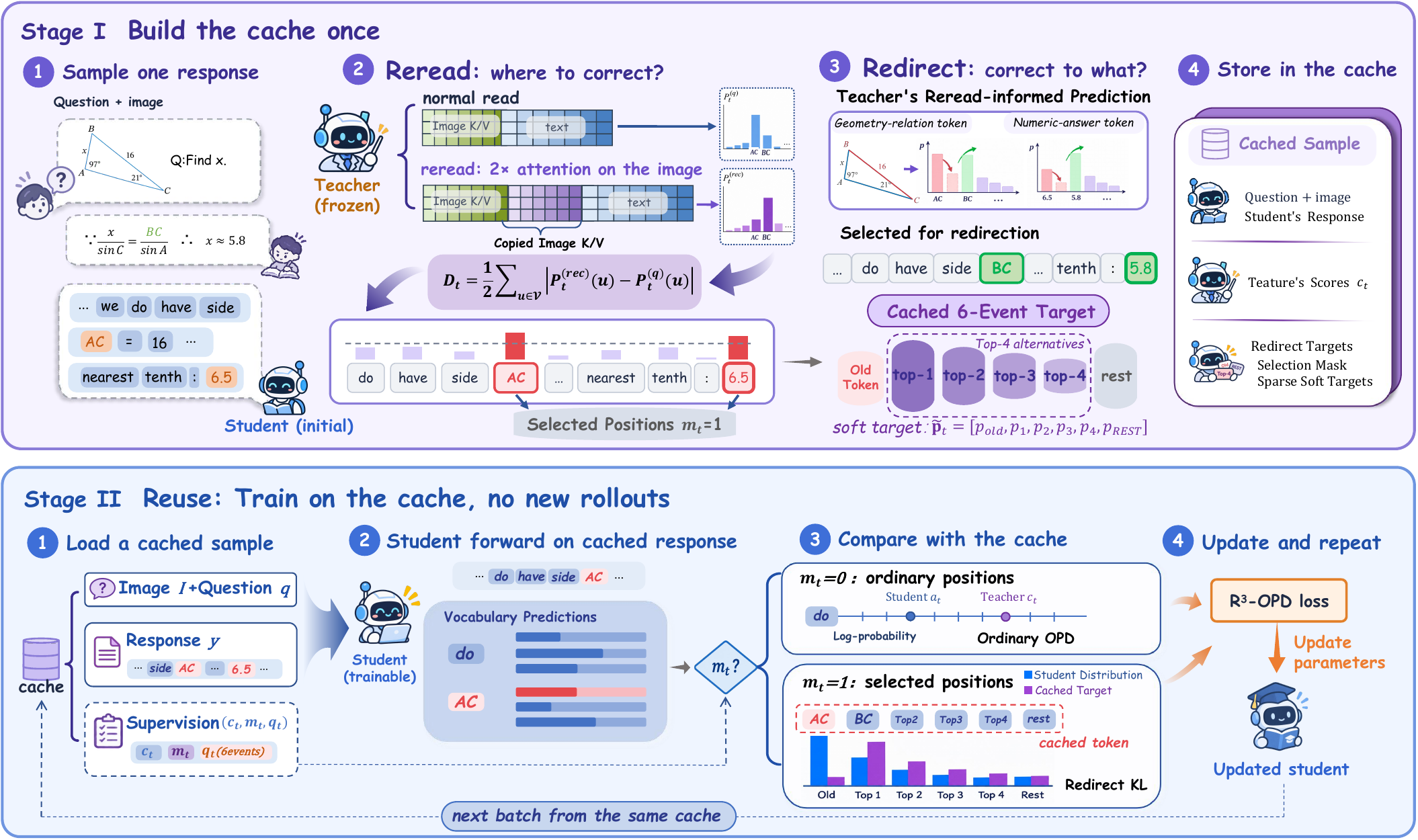}
  \caption{\textbf{Overview of \method.}
  \textbf{Stage~I (Cache once):} on a single rollout $y\sim\pi_{\theta_0}(\cdot\mid x)$ from the initial student, \textbf{Reread} contrasts the teacher's normal ($\pi_\phi$) and $2\times$ image-attention ($\tilde{\pi}_\phi$) passes to locate visually sensitive positions ($m_t=1$), and \textbf{Redirect} stores compact six-event targets there alongside scalar scores $\log\pi_\phi(y_t)$.
  \textbf{Stage~II (\textbf{Reuse}):} the teacher is unloaded and the student trains offline on the cache across epochs with no new rollouts.}
  \label{fig:overview}
\end{figure*}

\noindent\textbf{Offline OPD.}
Given a multimodal input $x$ (image and question), a student VLM $\pi_\theta$ generates a rollout $y=(y_1,\dots,y_T)$ over vocabulary $\mathcal{V}$.
Writing $\pi_\theta(u)$ and $\pi_\phi(u)$ for the student and frozen teacher probabilities of next token $u\in\mathcal{V}$ given $(x,y_{<t})$, on-policy distillation (OPD)~\cite{agarwal2024gkd,gu2024minillm,lu2025onpolicy} minimizes the reverse KL divergence along student rollouts:
\begin{equation}
  \mathcal{L}_{\text{OPD}}=\mathbb{E}_{y\sim\pi_\theta}\Big[\frac{1}{T}\sum_{t}\mathrm{KL}\big(\pi_\theta\,\|\,\pi_\phi\big)\Big].
  \label{eq:opd}
\end{equation}
In practice, OPD optimizes the sampled-token surrogate $\ell^{\text{rew}}_t=w_t\,\mathrm{sg}\!\big(\log\frac{\pi_\theta(y_t)}{\pi_\phi(y_t)}\big)\log\pi_\theta(y_t)$, where $\mathrm{sg}(\cdot)$ stops gradients and $w_t\ge 0$ weights token $y_t$ ($w_t=1$ in Standard OPD; scaled via two-view contrast in visual OPD~\cite{liu2026vaopd}).
Resampling $n$ rollouts per input across $E$ epochs over $N$ inputs requires $EnN$ online generations ($2EnN$ teacher passes with two views).

\emph{Offline OPD}~\cite{ko2025distillm2,wu2026lightningopd} avoids repeated sampling by drawing a single rollout $y\sim\pi_{\theta_0}(\cdot\mid x)$ once from the initial student $\pi_{\theta_0}$, caching $\log\pi_\phi(y_t)$, and training $\pi_\theta$ on fixed $(x,y)$ for $E$ epochs, cutting rollout generation from $EnN$ to $N$ while preserving on-policy prefixes $y_{<t}$.
However, with respect to student logit $z_u$ ($u\in\mathcal{V}$) at position $t$, the reweighted surrogate has gradient
\begin{equation}
  \frac{\partial \ell^{\text{rew}}_t}{\partial z_u}
  = w_t\log\frac{\pi_\theta(y_t)}{\pi_\phi(y_t)}\Big(\mathbb{I}[u=y_t]-\pi_\theta(u)\Big).
  \label{eq:reweight_grad}
\end{equation}
When $y_t$ is an overestimated visual mistake ($\pi_\theta(y_t)>\pi_\phi(y_t)$) and $y$ is never resampled, enlarging $w_t$ lowers $z_{y_t}$ while raising every alternative $u\neq y_t$ strictly in proportion to $\pi_\theta(u)$, independent of $\pi_\phi(u)$.
Effective visual offline OPD thus requires locating sparse image-dependent positions in one pass and storing compact candidate targets.

\section{Method}
\label{sec:method}

\noindent\textbf{Overview.}
Given a training set $\mathcal{D}$ and a frozen teacher $\pi_\phi$, \method instantiates \textbf{one-rollout distillation} for offline OPD (Fig.~\ref{fig:overview}).
For each input $x\in\mathcal{D}$, the initial student $\pi_{\theta_0}$ samples a single response $y\sim\pi_{\theta_0}(\cdot\mid x)$ once, and the teacher provides visually targeted guidance on $y$ so that the resulting cache can be reused across every training epoch.
Because a fixed cached response never explores what the student would write after a correction, the teacher's feedback on $y$ must be both well placed and well directed before offline training begins.
\textbf{Reread} places it: the teacher's normal pass cannot tell whether a token depends on the image, so Reread scores the response again with amplified image attention and selects the positions where the teacher's full distribution shifts most (Sec.~\ref{sec:reread}).
\textbf{Redirect} directs it: penalizing the generated token alone sends freed probability to the student's own runner-up choices, so Redirect compresses the rereading distribution at each selected position into an explicit six-event target (Sec.~\ref{sec:redirect}).
\textbf{Reuse} then caches the response, normal-pass token scores, and selected six-event targets once, unloads the teacher, and trains the student offline across $E$ epochs with a hybrid objective while keeping zero inference overhead (Sec.~\ref{sec:reuse}).
Together, the three components turn a cached rollout per input into targeted multimodal supervision without online exploration.

%-------------------------------------------------------------------------
\subsection{Reread: Locating Where to Correct}
\label{sec:reread}

Nothing in a cached response marks which of its tokens depend on the image.
Reread finds them in one pass: after scoring the response $y$ in a normal pass to obtain $\pi_\phi$, the frozen teacher scores the same response a second time in a rereading pass, measures how far its next-token distribution shifts at each position, and selects the largest shifts.

\vspace{1mm}
\noindent\textbf{Rereading the Image.}
The teacher's normal distribution $\pi_\phi$ mixes what it reads from the image with what it expects from language priors alone, so $\pi_\phi$ by itself does not reveal which predictions rest on visual evidence.
To separate the two without corrupting the image, we ask how the teacher's prediction changes when it attends more strongly to the same intact image, letting the teacher read the image twice.
In every attention layer of the teacher's language model, a query $\mathbf{q}$ from a response position attends to duplicated image keys and values,
\begin{equation}
  \mathrm{Attn}_{v}(\mathbf{q})=\mathrm{softmax}\Big(\frac{\mathbf{q}\,[K_{\text{img}};K]^{\top}}{\sqrt{d}}\Big)\,[V_{\text{img}};V],
  \label{eq:reread}
\end{equation}
where $K,V$ cover all context tokens, $K_{\text{img}},V_{\text{img}}$ repeat those of the image with their original positional encodings, and $d$ is the head dimension.
Each image token thus receives twice its attention weight before normalization: the response attends more to the image, while relative attention within the image and within the text remains unchanged, looking at the exact same visual evidence more strongly.
We denote the resulting next-token distribution at position $t$ by $\tilde{\pi}_\phi$.
Positions where $\tilde{\pi}_\phi$ departs from $\pi_\phi$ are those whose judgment hinges on the image.
Rereading is training-free, introduces no degraded view, and costs one extra teacher forward pass per input.

\vspace{1mm}
\noindent\textbf{Measuring the Shift.}
A position warrants redirection when rereading changes the teacher's judgment there.
We measure this change by the probability mass moved across the entire vocabulary, \ie, the total variation distance
\begin{equation}
  D_t=\frac{1}{2}\sum_{u\in\mathcal{V}}\big|\tilde{\pi}_\phi(u)-\pi_\phi(u)\big|,
  \label{eq:tv}
\end{equation}
which ranges from $0$ (no change) to $1$ (disjoint support).
Because $D_t$ sums over every token in $\mathcal{V}$, it captures not only changes on the cached token $y_t$ itself, but also shifts among candidate alternatives that leave $\pi_\phi(y_t)$ nearly unchanged, such as the teacher's preferred correction switching sharply toward a visual candidate (Fig.~\ref{fig:overview}).
Both $\pi_\phi$ and $\tilde{\pi}_\phi$ are computed on the fly and discarded after cache construction.

\vspace{1mm}
\noindent\textbf{Selecting Positions.}
We restrict candidates to lexical tokens (tokens containing letters or digits, excluding a small set of function words), since punctuation and formatting carry little visual content.
Each response receives an adaptive budget $k$ equal to the number of its lexical positions satisfying $|\delta_t|>\tau$, where $\delta_t=\log\tfrac{1}{2}\big(\pi_\phi(y_t)+\tilde{\pi}_\phi(y_t)\big)-\log\pi_\phi(y_t)$ measures the shift on the generated token alone, so responses relying more heavily on the image receive proportionally more corrections.
Within each response, we set $m_t=1$ at the $k$ lexical positions with the largest $D_t$ (breaking ties by position) and $m_t=0$ elsewhere.
The rereading pass is used solely to determine $m_t$ and build redirection targets; unselected positions, student updates, and test-time inference never invoke image rereading.

%-------------------------------------------------------------------------
\subsection{Redirect: Specifying What to Correct To}
\label{sec:redirect}

Suppressing $y_t$ at a selected position ($m_t=1$) does not tell the student what to predict instead.
Redirect specifies where probability mass should move by compressing the rereading distribution $\tilde{\pi}_\phi$ into a compact six-event target and supervising the student toward it.

\vspace{1mm}
\noindent\textbf{Building the Six-Event Target.}
At each selected position ($m_t=1$), let $a_{t,1},\dots,a_{t,4}$ denote the four highest-probability tokens under $\tilde{\pi}_\phi$ excluding $y_t$, and let $R_t=\mathcal{V}\setminus\{y_t,a_{t,1},\dots,a_{t,4}\}$ denote the rest of the vocabulary.
These six events, $\mathcal{A}_t=\big\{\{y_t\},\{a_{t,1}\},\dots,\{a_{t,4}\},R_t\big\}$, form an exact partition of $\mathcal{V}$.
Writing $\pi(e)=\sum_{u\in e}\pi(u)$ for any token set $e$, the target distribution is $\tilde{\pi}_\phi(e)$ for $e\in\mathcal{A}_t$.
Keeping the residual mass $\tilde{\pi}_\phi(R_t)$ as a single event makes $\tilde{\pi}_\phi$ a proper probability distribution on $\mathcal{A}_t$ without renormalization, requiring only five token IDs and six log-probabilities per selected position.

\vspace{1mm}
\noindent\textbf{Redirected Visual Term.}
At selected positions ($m_t=1$), Redirect supervises the student with the \emph{visual term}, a forward KL divergence over the six events:
\begin{equation}
  \ell^{\text{vis}}_t=\sum_{e\in\mathcal{A}_t}\tilde{\pi}_\phi(e)\log\frac{\tilde{\pi}_\phi(e)}{\pi_\theta(e)}.
  \label{eq:vis}
\end{equation}
Forward KL ensures that the student places probability mass on every event favored by the rereading pass, including visual candidates to which the initial student assigned near-zero probability.
With respect to the student's logit $z_j$ of each listed token $j\in\{y_t,a_{t,1},\dots,a_{t,4}\}$, its gradient is simply $\pi_\theta(j)-\tilde{\pi}_\phi(j)$, while tokens in $R_t$ scale together (proof in Appendix~\ref{sec:supp_proof}): unlike scalar reweighting (Sec.~\ref{sec:prelim}), the update raises precisely the tokens that $\tilde{\pi}_\phi$ favors more than $\pi_\theta$ does, so the correction direction comes explicitly from the teacher rather than the student's prior (Fig.~\ref{fig:overview}).

%-------------------------------------------------------------------------
\subsection{Reuse: Offline Training on the Cache}
\label{sec:reuse}

\begin{algorithm}[t]
  \caption{Training procedure of \method}
  \label{alg:r3opd}
  \small
  \begin{algorithmic}[1]
    \Require inputs $\mathcal{D}$, student $\pi_{\theta_0}$, teacher $\pi_\phi$, epochs $E$, $\tau$, $\lambda$
    \Statex \textbf{Stage I: Cache construction (run once)}
    \For{each input $x\in\mathcal{D}$}
      \State Sample one rollout $y\sim\pi_{\theta_0}(\cdot\mid x)$
      \State Score $y$ in normal ($\pi_\phi$) and rereading ($\tilde{\pi}_\phi$) passes
      \State Select top-$k$ lexical tokens by $D_t$ (Eq.~\ref{eq:tv}) \Comment{Reread}
      \State Build six-event target $\tilde{\pi}_\phi(e)$ at $m_t\!=\!1$ \Comment{Redirect}
      \State Cache $\big(y,\{\log\pi_\phi(y_t)\}_t,\{m_t\}_t,\{\tilde{\pi}_\phi(e)\}_{m_t=1}\big)$
    \EndFor
    \Statex \textbf{Stage II: Multi-epoch offline training (student only)}
    \For{epoch $=1,\dots,E$}
      \For{each batch $\mathcal{B}$ of cached rollouts}
        \State Forward student on $(x,y)\in\mathcal{B}$ for $\pi_\theta$ \Comment{Reuse}
        \State Minimize hybrid loss $\mathcal{L}$ (Eq.~\ref{eq:loss}) and update $\theta$
      \EndFor
    \EndFor
    \State \Return $\pi_\theta$ \Comment{inference: student alone}
  \end{algorithmic}
\end{algorithm}

Once Reread and Redirect finish processing $\mathcal{D}$, everything needed for distillation is written once to a compact cache, and Reuse trains the student across $E$ epochs without generating new rollouts or querying the teacher (Algorithm~\ref{alg:r3opd}).

\vspace{1mm}
\noindent\textbf{One-Off Cache.}
For each input $x$, the cache stores the single rollout $y$, the normal-pass log-probabilities $\log\pi_\phi(y_t)$ for all positions, the binary mask $m_t$, and the six-event targets $\tilde{\pi}_\phi(e)$ ($e\in\mathcal{A}_t$) at selected positions ($m_t=1$).
Because only five token IDs and six scalars are recorded at a sparse subset of lexical positions, the entire cache remains tens of megabytes rather than hundreds of gigabytes for full $|\mathcal{V}|$-logit caching, and the teacher is permanently unloaded.

\vspace{1mm}
\noindent\textbf{Ordinary Prefix Term and Hybrid Offline Loss.}
During offline training, the student performs a single parallel forward pass on each cached pair $(x,y)$ to compute its current next-token distributions $\pi_\theta(\cdot\mid x,y_{<t})$ at all positions simultaneously.
At unselected positions ($m_t=0$), Reuse applies the \emph{ordinary term}, the unweighted sampled-token form of Eq.~\eqref{eq:opd}~\cite{lu2025onpolicy}:
\begin{equation}
  \ell^{\text{ord}}_t=\mathrm{sg}\!\left(\log\frac{\pi_\theta(y_t)}{\pi_\phi(y_t)}\right)\log\pi_\theta(y_t),
  \label{eq:ord}
\end{equation}
which gathers only the cached token's probability $\pi_\theta(y_t)$ and aligns it with $\pi_\phi(y_t)$ on the student's own prefixes.
At selected positions ($m_t=1$), the student gathers the six cached events in $\mathcal{A}_t$ and replaces $\ell^{\text{ord}}_t$ with $\ell^{\text{vis}}_t$ (Eq.~\ref{eq:vis}); replacing rather than adding avoids pulling $y_t$ simultaneously toward $\pi_\phi(y_t)$ and $\tilde{\pi}_\phi(y_t)$.
Over a batch $\mathcal{B}$ of cached rollouts containing $Z$ response tokens, the student minimizes
\begin{equation}
  \mathcal{L}=\frac{1}{Z}\sum_{y\in\mathcal{B}}\sum_{t}\Big[(1-m_t)\,\ell^{\text{ord}}_t+\lambda\,m_t\,\ell^{\text{vis}}_t\Big],
  \label{eq:loss}
\end{equation}
where $\lambda>0$ weights the redirected visual term ($\lambda=1$ by default, weighting every token position equally).

\vspace{1mm}
\noindent\textbf{Inference and Cost.}
At test time, the distilled student $\pi_\theta$ generates responses alone in a standard single pass, incurring zero deployment overhead over the base student.
During training, \method generates $N$ rollouts once and runs $2N$ teacher forward passes in total, replacing the $EnN$ student generations and $EnN$ (or $2EnN$) online teacher passes of standard and visual OPD.

\section{Experiments}
\label{sec:exp}

%-------------------------------------------------------------------------
\subsection{Experimental Setup}
\label{sec:exp_setup}

\noindent\textbf{Datasets and Metrics.}
We train on the Geometry3K~\cite{lu2021intergps} training split (2,101 inputs) without reference answers, and report average accuracy over eight runs (avg@8) across ten benchmarks (15,346 questions) in two groups: \emph{math reasoning} (Geometry3K~\cite{lu2021intergps}, LogicVista~\cite{xiao2024logicvista}, MathVista~\cite{lu2024mathvista}, MathVerse~\cite{zhang2024mathverse}, and WeMath~\cite{qiao2024wemath}) and \emph{visual understanding} (MMStar~\cite{chen2024mmstar}, AI2D~\cite{kembhavi2016ai2d}, MMMU~\cite{yue2024mmmu}, HallusionBench~\cite{guan2024hallusionbench}, and OCRBench~\cite{liu2024ocrbench}).
All methods share the same prompts, decoding parameters, benchmark-specific deterministic scoring rules, and local text-only Qwen3-VL-8B-Instruct judge where answer extraction is needed.

\vspace{1mm}
\noindent\textbf{Baselines and Implementation.}
We compare \method against the base student and three distillation families sharing the same training inputs and three-epoch schedule: (1) \emph{off-policy distillation} (CoT-SFT and Off-policy KD on teacher responses); (2) \emph{online OPD} (Standard OPD~\cite{lu2025onpolicy} and VA-OPD~\cite{liu2026vaopd} with $n=4$ rollouts per input, plus $n=1$ in Sec.~\ref{sec:exp_efficiency}); and (3) \emph{offline OPD} adapted to VLMs (DistiLLM-2~\cite{ko2025distillm2} and Lightning OPD~\cite{wu2026lightningopd}).
In the primary setting, we distill Qwen3-VL-8B-Instruct into Qwen3-VL-2B-Instruct~\cite{qwen3vl} (with 4B and 32B teachers in Sec.~\ref{sec:exp_scaling}) across all student parameters on NVIDIA H20 GPUs using AdamW~\cite{loshchilov2019adamw} (global batch 16, peak learning rate $10^{-6}$, $\tau=0.1$\,nat, four redirection alternatives, and default $\lambda=1$).
Dataset splits, metric aggregation, image preprocessing, optimizer schedules, and decoding configurations are detailed in Appendix~\ref{sec:supp_setup}.

%-------------------------------------------------------------------------
\subsection{Main Results}
\label{sec:exp_main}

\begin{table*}[t]
\centering
\caption{\textbf{Main results on ten benchmarks} (Qwen3-VL-8B $\rightarrow$ Qwen3-VL-2B, avg@8 accuracy, \%). Cost is total training GPU hours normalized to \method ($1.0\times$; Fig.~\ref{fig:efficiency}); green arrows show gains over the strongest baseline.}
\label{tab:main}
\setlength{\tabcolsep}{4.6pt}
\resizebox{\textwidth}{!}{
\begin{tabular}{l cccccc cccccc c}
\toprule
\multirow{2}{*}{\textbf{Method}} & \multicolumn{6}{c}{\cellcolor{mathhdr}\textbf{Math Reasoning}} & \multicolumn{6}{c}{\cellcolor{vishdr}\textbf{Visual Understanding}} & \multirow{2}{*}{\textbf{Cost}} \\
\cmidrule(lr){2-7} \cmidrule(lr){8-13}
 & Geo3K & LogicVista & MathVista & MathVerse & WeMath & \cellcolor{avggray}\textbf{Avg} & MMStar & AI2D & MMMU & HalluB & OCRBench & \cellcolor{avggray}\textbf{Avg} & \\
\midrule
Base & 52.1 & 37.5 & 64.0 & 42.6 & 36.8 & \cellcolor{avggray}46.6 & 56.1 & 72.4 & 48.4 & 54.7 & 84.1 & \cellcolor{avggray}63.1 & -- \\
\midrule
CoT-SFT & 53.6 & 40.6 & 64.5 & 42.5 & 41.4 & \cellcolor{avggray}48.5 & 56.5 & 73.6 & 48.8 & 55.1 & 84.2 & \cellcolor{avggray}63.6 & 1.2$\times$ \\
Off-policy KD & 55.4 & 37.9 & 65.3 & 44.3 & 41.6 & \cellcolor{avggray}48.9 & 56.4 & 74.1 & 49.0 & 55.5 & 84.4 & \cellcolor{avggray}63.9 & 2.7$\times$ \\
\midrule
Standard OPD~\cite{lu2025onpolicy} & 55.7 & 39.7 & 65.0 & 43.8 & 41.9 & \cellcolor{avggray}49.2 & 56.4 & 74.0 & 49.4 & 55.1 & 84.4 & \cellcolor{avggray}63.8 & 10.9$\times$ \\
VA-OPD~\cite{liu2026vaopd} & 56.6 & 42.6 & 65.4 & 43.9 & 42.8 & \cellcolor{avggray}50.3 & 56.7 & 74.4 & 49.9 & 55.3 & 84.1 & \cellcolor{avggray}64.1 & 11.5$\times$ \\
\midrule
DistiLLM-2~\cite{ko2025distillm2} & 57.6 & 38.8 & 65.7 & 45.6 & 42.9 & \cellcolor{avggray}50.1 & 55.4 & 74.7 & 49.2 & 54.6 & \textbf{84.6} & \cellcolor{avggray}63.7 & 4.0$\times$ \\
Lightning OPD~\cite{wu2026lightningopd} & 54.4 & 40.8 & 67.0 & 45.2 & 44.1 & \cellcolor{avggray}50.3 & 55.8 & 74.8 & 49.9 & 55.3 & 84.3 & \cellcolor{avggray}64.0 & 2.1$\times$ \\
\midrule
\textbf{\method (ours)} & \textbf{66.1} & \textbf{44.2} & \textbf{67.5} & \textbf{48.1} & \textbf{49.8} & \cellcolor{bestgreen}\textbf{55.1}\,{\scriptsize\textcolor{gaindarkgreen}{$\uparrow$4.8}} & \textbf{57.9} & \textbf{75.8} & \textbf{51.2} & \textbf{56.2} & \textbf{84.6} & \cellcolor{bestgreen}\textbf{65.2}\,{\scriptsize\textcolor{gaindarkgreen}{$\uparrow$1.1}} & \textbf{1.0$\times$} \\
\bottomrule
\end{tabular}
}
\end{table*}

\begin{table*}[t]
\centering
\caption{\textbf{Component ablations on the five math reasoning benchmarks} (avg@8 accuracy, \%). All variants share the cached rollouts, lexical filter, selection budget, and recipe; green arrows show gains over One-Rollout OPD.}
\label{tab:ablation}
\setlength{\tabcolsep}{5.4pt}
\resizebox{\textwidth}{!}{
\begin{tabular}{l ccc ccccc c}
\toprule
\multirow{2}{*}{\textbf{Variant}} & \multicolumn{3}{c}{\textbf{Offline Supervision Design}} & \multicolumn{6}{c}{\cellcolor{mathhdr}\textbf{Math Reasoning Benchmarks}} \\
\cmidrule(lr){2-4} \cmidrule(lr){5-10}
 & Position Select & Target Source & Target Form & Geo3K & LogicVista & MathVista & MathVerse & WeMath & \cellcolor{avggray}\textbf{Avg} \\
\midrule
One-Rollout OPD (Reuse only) & -- & Normal ($\pi_\phi$) & Sampled token & 63.4 & 42.4 & 65.0 & 46.0 & 46.9 & \cellcolor{avggray}52.7 \\
w/o Reread & Random & Normal ($\pi_\phi$) & Six-event ($\mathcal{A}_t$) & 63.6 & 42.9 & 64.7 & 46.2 & 47.1 & \cellcolor{avggray}52.9\,{\scriptsize\textcolor{gaindarkgreen}{$\uparrow$0.2}} \\
\midrule
Visual reweighting & TV shift ($D_t$) & Normal ($\pi_\phi$) & Weighted ($\times\,w_t$) & 64.1 & 42.9 & 65.3 & 46.7 & 47.3 & \cellcolor{avggray}53.2\,{\scriptsize\textcolor{gaindarkgreen}{$\uparrow$0.5}} \\
Normal-pass target & TV shift ($D_t$) & Normal ($\pi_\phi$) & Six-event ($\mathcal{A}_t$) & 64.2 & 43.3 & 65.6 & 47.6 & 48.0 & \cellcolor{avggray}53.7\,{\scriptsize\textcolor{gaindarkgreen}{$\uparrow$1.0}} \\
Binary target ($y_t$ vs.\ rest) & TV shift ($D_t$) & Reread ($\tilde{\pi}_\phi$) & Two-event ($\{y_t\},R_t$) & 65.2 & 43.5 & 65.8 & 47.3 & 48.9 & \cellcolor{avggray}54.1\,{\scriptsize\textcolor{gaindarkgreen}{$\uparrow$1.4}} \\
\midrule
Random selection & Random & Reread ($\tilde{\pi}_\phi$) & Six-event ($\mathcal{A}_t$) & 64.5 & 43.2 & 65.5 & 47.4 & 48.3 & \cellcolor{avggray}53.8\,{\scriptsize\textcolor{gaindarkgreen}{$\uparrow$1.1}} \\
Token-shift selection & Token shift ($\delta_t$) & Reread ($\tilde{\pi}_\phi$) & Six-event ($\mathcal{A}_t$) & 65.1 & 43.1 & 65.9 & 47.9 & 49.2 & \cellcolor{avggray}54.2\,{\scriptsize\textcolor{gaindarkgreen}{$\uparrow$1.5}} \\
\midrule
\textbf{\method (full)} & \textbf{TV shift ($D_t$)} & \textbf{Reread ($\tilde{\pi}_\phi$)} & \textbf{Six-event ($\mathcal{A}_t$)} & \textbf{66.1} & \textbf{44.2} & \textbf{67.5} & \textbf{48.1} & \textbf{49.8} & \cellcolor{bestgreen}\textbf{55.1}\,{\scriptsize\textcolor{gaindarkgreen}{$\uparrow$2.4}} \\
\bottomrule
\end{tabular}
}
\end{table*}

\noindent\textbf{Overall Comparison.}
Table~\ref{tab:main} shows that \method achieves the highest accuracy on every benchmark (tying DistiLLM-2 on OCRBench), lifting the ten-benchmark average from $54.9\%$ (Base) and $57.2\%$ (VA-OPD and Lightning OPD) to $60.1\%$ while improving math reasoning and visual understanding averages by $4.8$ and $1.1$ points at the lowest training cost ($1.0\times$).
The largest gains appear on multi-step geometric and mathematical reasoning (Geometry3K, WeMath, and MathVerse), and transfer consistently to general diagram and multimodal understanding (MMStar, AI2D, and MMMU).
At the same time, \method preserves and slightly improves visual perception on HallusionBench and OCRBench, indicating that distilling on geometry rollouts strengthens generalizable visual grounding rather than overfitting to domain-specific templates.

\vspace{1mm}
\noindent\textbf{Comparison Across Distillation Paradigms.}
Off-policy KD improves modestly over CoT-SFT through token-level teacher supervision yet remains bounded by exposure bias on teacher-written prefixes.
Online visual reweighting (VA-OPD) improves over uniform Standard OPD, yet remains tied to twelve online rollouts per input ($11.5\times$ cost).
Adapting text-oriented offline OPD methods (DistiLLM-2 and Lightning OPD) lowers compute relative to online OPD and matches VA-OPD on math reasoning, but both still trail \method by nearly $5$ points on math reasoning and slightly degrade MMStar below the base student.
Sequence-level contrastive objectives and teacher CoT-SFT warm-up therefore cannot replace locating and explicitly redirecting sparse visually sensitive tokens on the student's own prefixes.

%-------------------------------------------------------------------------
\subsection{Ablation and Component Analysis}
\label{sec:exp_ablation}

\noindent\textbf{Division of Labor Across Components.}
Table~\ref{tab:ablation} supports a clear division of labor on the exact same cached rollouts: Reuse preserves on-policy prefix alignment, Reread identifies where visual supervision is needed and supplies visually grounded distributions, and Redirect provides explicit correction directions.
\textbf{One-Rollout OPD} (\emph{Reuse only})---reusing one initial-student rollout across epochs with the ordinary reverse-KL term $\ell^{\text{ord}}_t$ alone---already surpasses Off-policy KD ($48.9\%$) and online VA-OPD ($50.3\%$) on math reasoning ($52.7\%$).
Unlike repeated online resampling, which introduces high-variance trajectory drift across long multimodal chains of thought, optimizing over one fixed student rollout provides stable multi-epoch supervision while preserving on-policy prefix alignment.
Crucially, even on top of this strong baseline, adding Reread and Redirect yields a further $+2.4$-point improvement ($55.1\%$).
Removing the rereading pass (\emph{w/o Reread}) brings negligible change, whereas adding $D_t$ localization alone (\emph{Normal-pass target}) or $\tilde{\pi}_\phi$ supervision at random positions (\emph{Random selection}) yields partial gains, and combining both achieves the full $+2.4$-point improvement.
In particular, comparing \emph{Normal-pass target} ($53.7\%$) against full \method ($55.1\%$) isolates a $+1.4$-point gain on the exact same $D_t$-selected positions, showing that $2\times$ image attention also sharpens the teacher's visual target distribution itself.

\vspace{1mm}
\noindent\textbf{Why Full-Distribution Selection and Explicit Redirection Matter.}
Under the same $D_t$-selected positions, scalar reweighting (\emph{Visual reweighting}) adds only $+0.5$ points over One-Rollout OPD, confirming that suppressing a wrong cached token without resampling merely shifts probability along the student's own prior (Sec.~\ref{sec:prelim}).
Even under $\tilde{\pi}_\phi$, collapsing the six-event target into $\{y_t,\mathcal{V}\setminus\{y_t\}\}$ (\emph{Binary target}) drops accuracy by $1.0$ point because non-sampled visual candidates are no longer distinguished.
Likewise, replacing full-distribution shift $D_t$ with single-token shift $\delta_t$ (\emph{Token-shift selection}) loses $0.9$ points, and applying $\tilde{\pi}_\phi$ at random positions (\emph{Random selection}, $53.8\%$) drops $1.3$ points below full \method, confirming that image rereading reorders candidate alternatives even when $y_t$ changes modestly and that concentrating six-event targets on high-$D_t$ positions is essential.
Additional token-level diagnostics are reported in Appendix~\ref{sec:supp_diagnostics}.

%-------------------------------------------------------------------------
\subsection{Training Efficiency}
\label{sec:exp_efficiency}

\begin{figure}[t]
  \centering
  \includegraphics[width=\linewidth]{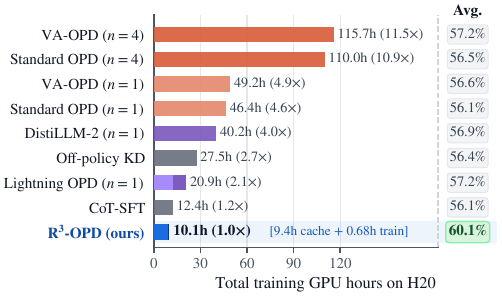}
  \caption{\textbf{End-to-end training GPU hours and 10-benchmark accuracy} on H20 GPUs. Stacked bars mark SFT warm-up for Lightning OPD and cache vs.\ update time for \method.}
  \label{fig:efficiency}
\end{figure}

\begin{table*}[t]
\centering
\caption{\textbf{Scaling across teacher sizes} (Qwen3-VL-4B / 8B / 32B $\rightarrow$ Qwen3-VL-2B; avg@8 accuracy, \%). GPU\,h measures total H20 training cost; green arrows show gains over the stronger online OPD baseline.}
\label{tab:scaling}
\setlength{\tabcolsep}{4.1pt}
\resizebox{\textwidth}{!}{
\begin{tabular}{ll cccccc cccccc c}
\toprule
\multirow{2}{*}{\textbf{Teacher}} & \multirow{2}{*}{\textbf{Method}} & \multicolumn{6}{c}{\cellcolor{mathhdr}\textbf{Math Reasoning}} & \multicolumn{6}{c}{\cellcolor{vishdr}\textbf{Visual Understanding}} & \multirow{2}{*}{\textbf{GPU\,h}} \\
\cmidrule(lr){3-8} \cmidrule(lr){9-14}
 & & Geo3K & LogicVista & MathVista & MathVerse & WeMath & \cellcolor{avggray}\textbf{Avg} & MMStar & AI2D & MMMU & HalluB & OCRBench & \cellcolor{avggray}\textbf{Avg} & \\
\midrule
-- & Base (Qwen3-VL-2B) & 52.1 & 37.5 & 64.0 & 42.6 & 36.8 & \cellcolor{avggray}46.6 & 56.1 & 72.4 & 48.4 & 54.7 & 84.1 & \cellcolor{avggray}63.1 & -- \\
\midrule
\multirow{3}{*}{4B} & Standard OPD & 50.4 & 37.9 & 63.9 & 43.6 & 39.0 & \cellcolor{avggray}47.0 & 56.9 & 73.5 & 49.0 & 54.8 & 83.8 & \cellcolor{avggray}63.6 & 99.52 \\
 & VA-OPD & 49.8 & 38.8 & 64.1 & 44.6 & 40.3 & \cellcolor{avggray}47.5 & 56.5 & 73.9 & 49.6 & 54.7 & 83.9 & \cellcolor{avggray}63.7 & 105.75 \\
 & \textbf{\method (ours)} & \textbf{58.9} & \textbf{43.8} & \textbf{66.9} & \textbf{46.9} & \textbf{47.8} & \cellcolor{bestgreen}\textbf{52.8}\,{\scriptsize\textcolor{gaindarkgreen}{$\uparrow$5.3}} & \textbf{57.4} & \textbf{75.2} & \textbf{51.1} & \textbf{55.6} & \textbf{84.3} & \cellcolor{bestgreen}\textbf{64.7}\,{\scriptsize\textcolor{gaindarkgreen}{$\uparrow$1.0}} & \textbf{9.03} \\
\midrule
\multirow{3}{*}{8B} & Standard OPD & 55.7 & 39.7 & 65.0 & 43.8 & 41.9 & \cellcolor{avggray}49.2 & 56.4 & 74.0 & 49.4 & 55.1 & 84.4 & \cellcolor{avggray}63.8 & 109.95 \\
 & VA-OPD & 56.6 & 42.6 & 65.4 & 43.9 & 42.8 & \cellcolor{avggray}50.3 & 56.7 & 74.4 & 49.9 & 55.3 & 84.1 & \cellcolor{avggray}64.1 & 115.74 \\
 & \textbf{\method (ours)} & \textbf{66.1} & \textbf{44.2} & \textbf{67.5} & \textbf{48.1} & \textbf{49.8} & \cellcolor{bestgreen}\textbf{55.1}\,{\scriptsize\textcolor{gaindarkgreen}{$\uparrow$4.8}} & \textbf{57.9} & \textbf{75.8} & \textbf{51.2} & \textbf{56.2} & \textbf{84.6} & \cellcolor{bestgreen}\textbf{65.2}\,{\scriptsize\textcolor{gaindarkgreen}{$\uparrow$1.1}} & \textbf{10.10} \\
\midrule
\multirow{3}{*}{32B} & Standard OPD & 57.4 & 42.0 & 68.5 & 45.7 & 45.1 & \cellcolor{avggray}51.7 & 58.3 & 75.9 & 50.9 & 55.6 & 85.1 & \cellcolor{avggray}65.2 & 114.07 \\
 & VA-OPD & 58.2 & 45.3 & 68.9 & 45.1 & 45.5 & \cellcolor{avggray}52.6 & 58.9 & 75.8 & 51.3 & 56.0 & 84.1 & \cellcolor{avggray}65.2 & 120.19 \\
 & \textbf{\method (ours)} & \textbf{66.9} & \textbf{46.9} & \textbf{69.6} & \textbf{48.4} & \textbf{51.5} & \cellcolor{bestgreen}\textbf{56.7}\,{\scriptsize\textcolor{gaindarkgreen}{$\uparrow$4.1}} & \textbf{60.1} & \textbf{77.0} & \textbf{52.8} & \textbf{56.2} & \textbf{87.1} & \cellcolor{bestgreen}\textbf{66.7}\,{\scriptsize\textcolor{gaindarkgreen}{$\uparrow$1.5}} & \textbf{11.45} \\
\bottomrule
\end{tabular}
}
\end{table*}

\noindent\textbf{Efficiency Breakdown and One-Rollout Sufficiency.}
Fig.~\ref{fig:efficiency} shows that \method accelerates end-to-end training by $11.5\times$ over $n=4$ VA-OPD while reaching the highest 10-benchmark average ($60.1\%$); $93\%$ of \method's budget is a one-off cache cost, whereas three epochs of student updates take under an hour ($0.68$\,GPU\,h).
\method also runs $2.1\times$ to $4.0\times$ faster than $n=1$ Lightning OPD and DistiLLM-2 by eliminating teacher CoT generation for SFT warm-up and per-epoch rollout refreshes, cutting generated and teacher-scored tokens by nearly an order of magnitude relative to $n=4$ visual OPD (token breakdown in Appendix~\ref{sec:supp_tokens}).
Reducing online OPD from $n=4$ to $n=1$ lowers compute yet still costs nearly $5\times$ more GPU hours than \method as rollouts are regenerated each epoch, while lowering accuracy to $56.1\%$ (Standard OPD) and $56.6\%$ (VA-OPD).
Six-event redirection turns one cached rollout into stable supervision ($60.1\%$), surpassing online OPD.

%-------------------------------------------------------------------------
\subsection{Scaling Across Teacher Sizes}
\label{sec:exp_scaling}

\begin{figure}[t]
  \centering
  \includegraphics[width=\linewidth]{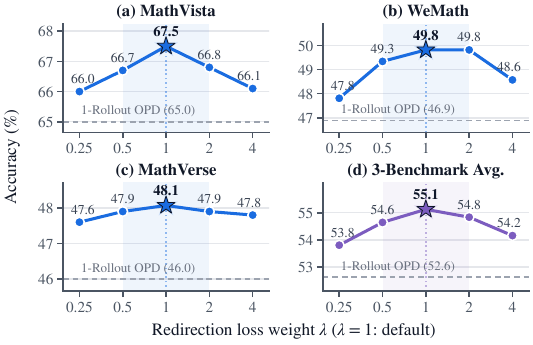}
  \caption{\textbf{Sensitivity to the redirection loss weight $\lambda$} (Eq.~\ref{eq:loss}). Stars mark the default $\lambda=1$ and dashed lines show One-Rollout OPD (1-Rollout OPD).}
  \label{fig:hyper}
\end{figure}

\begin{figure*}[t]
  \centering
  \includegraphics[width=\textwidth]{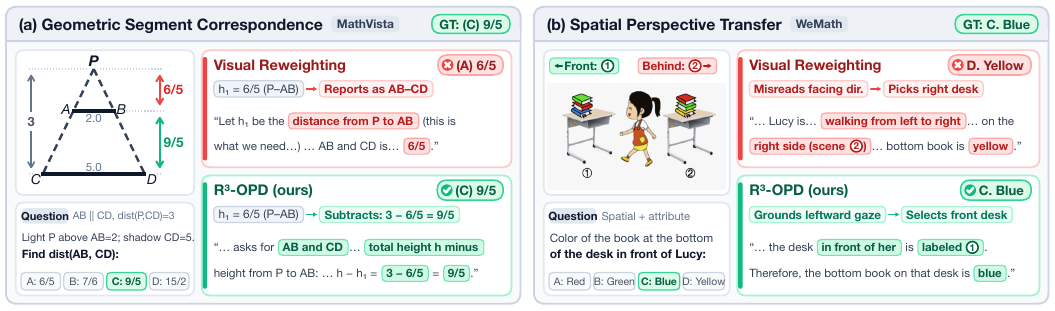}
  \caption{\textbf{Qualitative comparison between Visual Reweighting and \method} under the same $D_t$-selected positions and matched training recipe. Highlighted spans mark decisive geometric-correspondence tokens on MathVista (a) and spatial-perspective tokens on WeMath (b).}
  \label{fig:cases}
\end{figure*}

\noindent\textbf{Consistent Gains and Decoupled Scaling Cost.}
Table~\ref{tab:scaling} shows that \method achieves the highest accuracy on all ten benchmarks across 4B, 8B, and 32B teachers, improving math reasoning by $4.1$ to $5.3$ points over VA-OPD at $10.5\times$ to $11.7\times$ lower GPU cost.
With a compact 4B teacher, online OPD slightly degrades Geometry3K below the base student, whereas explicit visual redirection still yields a large gain ($+6.8$ over base).
Because initial 2B rollout generation and student updates do not depend on teacher size, scaling the teacher $8\times$ from 4B to 32B adds only $2.4$\,GPU\,h to \method without co-loading the 32B teacher during student training.
Consequently, 4B \method matches 32B online VA-OPD at $13.3\times$ lower cost, while 32B \method surpasses 4B VA-OPD by $6.1$ overall points at $9.2\times$ higher speed and lifts visual understanding from $63.7\%$ to $66.7\%$, transferring fine-grained perceptual cues from larger teachers through compact six-event redirection targets at zero deployment overhead.

%-------------------------------------------------------------------------
\subsection{Hyper-parameter Sensitivity and Case Study}
\label{sec:exp_hyper}

\noindent\textbf{Sensitivity to Redirection Weight $\lambda$.}
Fig.~\ref{fig:hyper} varies $\lambda\in\{0.25,0.5,1,2,4\}$ on the same cache across MathVista, WeMath, and MathVerse.
All settings outperform One-Rollout OPD and online VA-OPD, and accuracy stays stable within $0.5$ average points across $\lambda\in[0.5,2]$, peaking at the unweighted default $\lambda=1$.
Very small weights ($\lambda=0.25$) under-use the rereading targets, whereas overly large weights ($\lambda=4$) over-weight selected tokens relative to prefix alignment, showing that direct replacement ($\lambda=1$) remains robust across a $16\times$ weight range ($\tau,K,E$ sweeps in Appendix~\ref{sec:supp_hyper}).

\vspace{1mm}
\noindent\textbf{Qualitative Examples.}
Fig.~\ref{fig:cases} compares Visual Reweighting and \method trained on the exact same cached rollouts, $D_t$ selection mask, and optimization recipe.
In Fig.~\ref{fig:cases}a (MathVista), One-Rollout OPD also answers correctly, whereas Visual Reweighting computes the upper height $P\text{--}AB$ ($6/5$) yet reports it as the requested gap $AB\text{--}CD$; \method distinguishes the two segments and returns $3-6/5=9/5$.
In Fig.~\ref{fig:cases}b (WeMath), both One-Rollout OPD and Visual Reweighting fail despite reading each desk's book colors: Visual Reweighting misreads Lucy's leftward gaze and picks the desk behind her (\textcircled{2}, yellow), whereas \method grounds the front desk (\textcircled{1}, blue), transferring geometry-only redirection to spatial reasoning (complete responses in Appendix~\ref{sec:supp_cases}).

\section{Related Work}
\label{sec:related}

\noindent\textbf{On-Policy Distillation and Efficiency.}
On-policy distillation (OPD), including GKD, MiniLLM, and the approach of Thinking Machines, mitigates exposure bias by training students on their own generations, but requires repeated rollouts and teacher evaluation~\cite{agarwal2024gkd,gu2024minillm,lu2025onpolicy}. DistiLLM, DistiLLM-2, Lightning OPD, and AsyncOPD improve efficiency through better response utilization or asynchronous generation, yet primarily focus on text-only models~\cite{ko2024distillm,ko2025distillm2,wu2026lightningopd,kang2026asyncopd}. TIDE and SparseOPD further preserve corrections beyond sampled tokens using compact candidate sets~\cite{yu2026tide,miao2026sparseopd}. \method brings offline OPD to VLMs by caching one visual rollout and sparse redirect targets at selected positions, enabling multi-epoch reuse without new rollouts. Since the offline student cannot observe its post-update generations, the cache must also provide an explicit correction direction at visually sensitive tokens.

\vspace{1mm}
\noindent\textbf{Visual Signals in VLM Distillation.}
Visual-aware OPD methods such as VA-OPD, OPD-V, VAD, FP-OPD, and Vision-OPD introduce visual signals through view comparison, visual attribution, or target reconstruction~\cite{liu2026vaopd,aniri2026opdv,zhang2026vad,xue2026fpopd,yuan2026visionopd}. More broadly, LLaVA-KD transfers multimodal output and feature-relation knowledge from large to small VLMs~\cite{cai2025llavakd}. Related inference-time approaches, including PAI, Qwen-LookAgain, and VCD, intervene in or contrast visual evidence to reduce hallucination~\cite{liu2024pai,chu2025lookagain,leng2024vcd}. In contrast to methods that alter the visual input, our \emph{Reread} keeps the input unchanged and increases visual attention only during cache construction to locate visually sensitive positions. Since merely suppressing an erroneous token may shift probability toward another wrong candidate, \emph{Redirect} additionally specifies what the student should predict instead.

\section{Conclusion}
\label{sec:conclusion}

We presented \method, a one-rollout offline on-policy distillation framework for vision-language models built around Reread, Redirect, and Reuse.
By locating sparse visually sensitive tokens via training-free image rereading and supplying compact six-event candidate targets on a single initial-student rollout, \method eliminates online rollout regeneration and teacher co-loading while preserving on-policy prefix alignment at zero deployment overhead.
Experiments across ten math reasoning and visual understanding benchmarks and 4B--32B teachers demonstrate consistent accuracy gains over off-policy, online, and offline OPD baselines alongside over an order-of-magnitude reduction in training GPU hours relative to online visual OPD.
Because cached responses are fixed after initial sampling, heavily off-track suffixes following an early catastrophic error remain unrefreshed, motivating extensions of one-rollout redirection to multi-turn and tool-augmented trajectories.

\section*{LLM Usage Statement}
We used LLM-based assistants (Gemini by Google and ChatGPT/Codex by OpenAI) to organize outlines and edit the language of the manuscript; to write and debug code for training, evaluation, experiment management, and plotting; to launch and monitor experiment jobs under the authors' direction; and to search the literature.
The authors designed the method and the experiments, decided what to run and report, and checked every reported number against the original logs.

{
    \small
    \bibliographystyle{ieeenat_fullname}
    \bibliography{main}
}

\clearpage
\appendix
\setcounter{table}{0}
\setcounter{figure}{0}
\setcounter{equation}{0}
\setcounter{algorithm}{0}
\setcounter{proposition}{0}
\renewcommand{\thetable}{S\arabic{table}}
\renewcommand{\thefigure}{S\arabic{figure}}
\renewcommand{\theequation}{S\arabic{equation}}
\renewcommand{\thealgorithm}{S\arabic{algorithm}}
\providecommand{\theHtable}{}\renewcommand{\theHtable}{S\arabic{table}}
\providecommand{\theHfigure}{}\renewcommand{\theHfigure}{S\arabic{figure}}
\providecommand{\theHequation}{}\renewcommand{\theHequation}{S\arabic{equation}}
\providecommand{\theHalgorithm}{}\renewcommand{\theHalgorithm}{S\arabic{algorithm}}
\providecommand{\theHproposition}{}\renewcommand{\theHproposition}{S\arabic{proposition}}
\makeatletter
\providecommand{\theHALG@line}{}\renewcommand{\theHALG@line}{S.\arabic{algorithm}.\arabic{ALG@line}}
\makeatother
\maketitlesupplementary
\setlength{\textfloatsep}{8.5pt}
\setlength{\dbltextfloatsep}{8.5pt}
\renewcommand{\topfraction}{0.90}
\renewcommand{\dbltopfraction}{0.90}
\renewcommand{\textfraction}{0.06}
\renewcommand{\floatpagefraction}{0.85}
\renewcommand{\dblfloatpagefraction}{0.85}
\setcounter{topnumber}{3}
\setcounter{dbltopnumber}{3}

\noindent\textit{Note: Section, equation, table, figure, and algorithm references without an ``S'' prefix refer to the main paper.}
\vspace{1.5mm}

%=========================================================================
\section{Training Algorithm and Theory}
\label{sec:supp_gradient}

\subsection{Complete Procedure and Code Organization}
\label{sec:supp_alg}

\begin{algorithm}[t]
  \caption{Two-stage implementation of \method}
  \label{alg:supp_r3opd}
  \small
  \begin{algorithmic}[1]
    \Require unlabeled inputs $\mathcal{D}$, initial student $\pi_{\theta_0}$, teacher $\pi_\phi$, lexical vocabulary $\mathcal{V}_{\text{lex}}$, threshold $\tau$, alternatives $K$ (default $K\!=\!4$), weight $\lambda$, epochs $E$
    \Statex \textbf{Stage I: One-off cache construction (run once)}
    \For{each multimodal input $x=(I,q)\in\mathcal{D}$}
      \State Sample one rollout $y=(y_1,\dots,y_{|y|})\sim\pi_{\theta_0}(\cdot\mid x)$
      \State Run normal teacher forward on $(I,q,y)$ to obtain $\pi_\phi(\cdot\mid x,y_{<t})$
      \State Duplicate visual KV pairs in $\pi_\phi$ and run rereading forward for $\tilde{\pi}_\phi(\cdot\mid x,y_{<t})$ \Comment{Reread}
      \State Compute lexical budget $k=\big|\{t:y_t\in\mathcal{V}_{\text{lex}},\,|\delta_t|>\tau\}\big|$
      \State Compute $D_t=\tfrac{1}{2}\sum_{u\in\mathcal{V}}|\tilde{\pi}_\phi(u)-\pi_\phi(u)|$ (Eq.~\ref{eq:tv}); set $m_t\!=\!1$ on top-$k$ lexical positions by $D_t$ and $m_t\!=\!0$ elsewhere
      \For{each selected position $t$ with $m_t=1$}
        \State Take top-$K$ non-$y_t$ tokens $a_{t,1},\dots,a_{t,K}$ under $\tilde{\pi}_\phi$
        \State Form exact $(K\!+\!2)$-event partition $\mathcal{A}_t=\big\{\{y_t\},\{a_{t,1}\},\dots,\{a_{t,K}\},R_t\big\}$ with $R_t=\mathcal{V}\setminus\{y_t,a_{t,1:K}\}$ \Comment{Redirect}
      \EndFor
      \State Store $\big(y,\{\log\pi_\phi(y_t)\}_{t=1}^{|y|},\{m_t\}_{t=1}^{|y|},\{\mathcal{A}_t,\tilde{\pi}_\phi(e)\}_{m_t=1}\big)$
    \EndFor
    \State Unload teacher $\pi_\phi$ from GPU memory
    \Statex \textbf{Stage II: Multi-epoch offline student updates (Reuse)}
    \State Initialize student $\theta\leftarrow\theta_0$
    \For{epoch $=1,\dots,E$}
      \For{each mini-batch $\mathcal{B}$ of cached rollouts}
        \State Compute student logits and $\pi_\theta(\cdot\mid x,y_{<t})$ on $(x,y)\in\mathcal{B}$
        \State Evaluate $\ell^{\text{ord}}_t$ (Eq.~\ref{eq:ord}) at $m_t\!=\!0$ and $(K\!+\!2)$-event $\ell^{\text{vis}}_t$ at $m_t\!=\!1$
        \State Update $\theta$ by descending $\nabla_\theta\mathcal{L}(\theta)$ (Eq.~\ref{eq:loss})
      \EndFor
    \EndFor
    \State \Return distilled student $\pi_\theta$ \Comment{standard inference without rereading}
  \end{algorithmic}
\end{algorithm}

Algorithm~\ref{alg:supp_r3opd} presents the implementation-level workflow of \method, expanding Sec.~\ref{sec:reuse}.
Throughout this appendix, uppercase $K$ denotes the number of explicit non-$y_t$ candidate tokens per selected position ($K=4$ by default, forming the six-event partition $\mathcal{A}_t$), whereas lowercase $k$ denotes the adaptive number of selected positions in a response.
Stage~I queries the teacher once over $\mathcal{D}$: for each input $x=(I,q)$, $\pi_{\theta_0}$ samples one rollout $y$, and $\pi_\phi$ scores $(x,y)$ in one normal prefill pass ($\pi_\phi$) and one training-free rereading pass ($\tilde{\pi}_\phi$) implemented via attention-key/value duplication on visual tokens with native RoPE positions preserved.
Stage~I caches one scalar $\log\pi_\phi(y_t)$ per token together with $K+1$ token IDs and $K+2$ event log-probabilities at $m_t=1$, after which Stage~II unloads $\pi_\phi$ and updates only $\pi_\theta$ across $E$ offline epochs.

\vspace{1mm}
\noindent\textbf{Open-Source Code Repository.}
To facilitate reproducibility, our public repository at {\small\url{\codeurl}} provides a self-contained implementation of \method, including: (i) \texttt{stage1\_rollout.py} for single-rollout vLLM generation; (ii) \texttt{stage1\_score.py} and \texttt{core/reread.py} for normal and KV-duplicated rereading teacher passes; (iii) \texttt{core/selection.py} and \texttt{core/objective.py} for lexical filtering, matched-budget full-distribution $D_t$ selection, six-event partition construction, and the hybrid loss $\mathcal{L}(\theta)$; (iv) \texttt{stage2\_train.py} and \texttt{run.sh} for distributed FSDP student training; (v) \texttt{eval/} for ten-benchmark avg@8 generation, rule/LLM-judge scoring, and group aggregation; and (vi) \texttt{check\_core.py} for deterministic CPU verification of event probability conservation, gradient support, tie-breaking rules, and the avg@8 evaluation protocol.

\subsection{Gradient Analysis and Proof of Proposition 1}
\label{sec:supp_proof}

\noindent\textbf{Why Scalar Reweighting Fails in Offline OPD.}
A cached initial-student rollout inevitably contains visually ungrounded tokens at perceptual decision points.
A seemingly natural extension of online visual OPD~\cite{liu2026vaopd} to the offline setting is to assign a larger scalar weight $w_t>1$ to visually sensitive positions of the cached rollout $y$.
Let $z_{t,u}$ denote the student's logit for token $u\in\mathcal{V}$ at position $t$, with $\pi_\theta(u)=\mathrm{softmax}(z_t)_u$.
Differentiating the scalar-reweighted reverse-KL surrogate $\ell^{\text{rew}}_t=w_t\,\mathrm{sg}\!\big(\log\frac{\pi_\theta(y_t)}{\pi_\phi(y_t)}\big)\log\pi_\theta(y_t)$ (Sec.~\ref{sec:prelim}) with respect to the student logit $z_{t,u}$ at step $t$ gives
\begin{equation}
  \frac{\partial \ell^{\text{rew}}_t}{\partial z_{t,u}}
  = w_t\log\frac{\pi_\theta(y_t)}{\pi_\phi(y_t)}\Big(\mathbb{I}[u=y_t]-\pi_\theta(u)\Big),
  \label{eq:supp_reweight_grad}
\end{equation}
where $\mathbb{I}[\cdot]$ denotes the indicator function.
Whenever $y_t$ is a visually erroneous token overestimated by the student ($\pi_\theta(y_t)>\pi_\phi(y_t)$), descending along Eq.~\eqref{eq:supp_reweight_grad} lowers $z_{t,y_t}$ ($u=y_t$) while increasing the logits of all remaining tokens $u\neq y_t$ strictly in proportion to the student's own probability $\pi_\theta(u)$, with zero dependence on $\pi_\phi(u)$ or $\tilde{\pi}_\phi(u)$.
Online visual OPD circumvents this directional blindness only because subsequent training iterations draw fresh rollouts from the updated policy and query the teacher on newly sampled tokens.
In one-rollout offline OPD, $y$ is never resampled: enlarging $w_t$ suppresses $y_t$ more aggressively while pushing freed probability mass toward the student's ungrounded runner-up prior rather than the teacher's visually grounded candidate alternative.

\vspace{1mm}
\noindent\textbf{Gradient and Bound of the Redirected Visual Term.}
\begin{proposition}
\label{prop:redirect}
Let $\mathcal{A}_t=\big\{\{y_t\},\{a_{t,1}\},\dots,\{a_{t,4}\},R_t\big\}$ be the six-event partition of $\mathcal{V}$ at a selected position ($m_t=1$).
For every explicit singleton event $\{j\}$ with $j\in\{y_t,a_{t,1},\dots,a_{t,4}\}$, the gradient of $\ell^{\text{vis}}_t$ (Eq.~\ref{eq:vis}) with respect to logit $z_{t,j}$ is
\begin{equation}
  \frac{\partial\ell^{\text{vis}}_t}{\partial z_{t,j}}=\pi_\theta(j)-\tilde{\pi}_\phi(j).
  \label{eq:supp_vis_singleton}
\end{equation}
For every residual token $u\in R_t$, its gradient is
\begin{equation}
  \frac{\partial\ell^{\text{vis}}_t}{\partial z_{t,u}}=\pi_\theta(u)\!\left(1-\frac{\tilde{\pi}_\phi(R_t)}{\pi_\theta(R_t)}\right).
  \label{eq:supp_vis_rest}
\end{equation}
Moreover, $0\le\ell^{\text{vis}}_t\le\mathrm{KL}\big(\tilde{\pi}_\phi\,\|\,\pi_\theta\big)$ over $\mathcal{V}$.
\end{proposition}

\noindent\textit{Proof.}
Write $\pi_\theta(u)=\exp(z_{t,u})/\sum_{v\in\mathcal{V}}\exp(z_{t,v})$ and, for each event $e\in\mathcal{A}_t$, $\pi_\theta(e)=\sum_{u\in e}\pi_\theta(u)$.
For any token $k\in\mathcal{V}$ and event $e\in\mathcal{A}_t$, differentiating $\log\pi_\theta(e)$ gives
$\partial\log\pi_\theta(e)/\partial z_{t,k}=\mathbb{I}[k\in e]\,\pi_\theta(k)/\pi_\theta(e)-\pi_\theta(k)$.
Because $\mathcal{A}_t$ partitions $\mathcal{V}$, each token $k$ belongs to a unique event $e_k\in\mathcal{A}_t$ and $\sum_{e\in\mathcal{A}_t}\tilde{\pi}_\phi(e)=1$.
Expanding $\ell^{\text{vis}}_t=\sum_{e\in\mathcal{A}_t}\tilde{\pi}_\phi(e)\log\tilde{\pi}_\phi(e)-\sum_{e\in\mathcal{A}_t}\tilde{\pi}_\phi(e)\log\pi_\theta(e)$ and differentiating with respect to $z_{t,k}$ yields
\begin{equation}
\begin{aligned}
  \frac{\partial\ell^{\text{vis}}_t}{\partial z_{t,k}}
  &= \sum_{e\in\mathcal{A}_t}\tilde{\pi}_\phi(e)\pi_\theta(k) - \tilde{\pi}_\phi(e_k)\frac{\pi_\theta(k)}{\pi_\theta(e_k)} \\
  &= \pi_\theta(k)-\tilde{\pi}_\phi(e_k)\frac{\pi_\theta(k)}{\pi_\theta(e_k)}.
\end{aligned}
\end{equation}
When $e_k=\{j\}$ is a singleton event, $\pi_\theta(e_k)=\pi_\theta(j)$ and $\tilde{\pi}_\phi(e_k)=\tilde{\pi}_\phi(j)$, which simplifies immediately to Eq.~\eqref{eq:supp_vis_singleton}.
When $k=u\in R_t$, setting $e_u=R_t$ yields Eq.~\eqref{eq:supp_vis_rest}, so residual tokens share a common multiplicative factor without introducing spurious preferences within $R_t$.
Finally, non-negativity follows from Gibbs' inequality on $\mathcal{A}_t$, and the upper bound $\ell^{\text{vis}}_t\le\mathrm{KL}(\tilde{\pi}_\phi\,\|\,\pi_\theta)$ follows from the data processing inequality for $f$-divergences under the deterministic coarse-graining map $u\mapsto e_u$ from $\mathcal{V}$ onto $\mathcal{A}_t$.\hfill$\square$

%=========================================================================
\section{Experimental Setup and Implementation}
\label{sec:supp_setup}

\subsection{Evaluation Benchmarks and Judging Protocol}
\label{sec:supp_benchmarks}

\begin{table}[t]
\centering
\caption{\textbf{Evaluation benchmarks, splits, and question counts} across the ten multimodal benchmarks ($15{,}346$ test instances in total).}
\label{tab:supp_benchmarks}
\small
\setlength{\tabcolsep}{4.8pt}
\resizebox{\linewidth}{!}{
\begin{tabular}{lllr}
\toprule
\textbf{Category} & \textbf{Benchmark} & \textbf{Split} & \textbf{Count} \\
\midrule
\multirow{5}{*}{\makecell[l]{Math\\Reasoning}} & Geometry3K~\cite{lu2021intergps} & test & 601 \\
 & LogicVista~\cite{xiao2024logicvista} & test & 448 \\
 & MathVista~\cite{lu2024mathvista} & testmini & 1,000 \\
 & MathVerse~\cite{zhang2024mathverse} & testmini & 3,940 \\
 & WeMath~\cite{qiao2024wemath} & testmini & 1,740 \\
\midrule
\multirow{5}{*}{\makecell[l]{Visual\\Understanding}} & MMStar~\cite{chen2024mmstar} & val & 1,500 \\
 & AI2D~\cite{kembhavi2016ai2d} & test & 3,088 \\
 & MMMU~\cite{yue2024mmmu} & val & 900 \\
 & HallusionBench~\cite{guan2024hallusionbench} & test & 1,129 \\
 & OCRBench~\cite{liu2024ocrbench} & test & 1,000 \\
\midrule
\rowcolor{avggray}\textbf{Total} & \multicolumn{2}{l}{10 Benchmarks ($122{,}768$ evals at avg@8)} & \textbf{15,346} \\
\bottomrule
\end{tabular}
}
\end{table}

Table~\ref{tab:supp_benchmarks} lists the evaluation splits and question counts across all ten benchmarks, spanning diagram-centric geometry and logic reasoning (Geometry3K, LogicVista, MathVista, MathVerse, and WeMath) and general visual perception, diagram comprehension, multidisciplinary knowledge, hallucination resistance, and OCR (MMStar, AI2D, MMMU, HallusionBench, and OCRBench).
At inference time, every checkpoint decodes with temperature $0.7$, top-$p$ $0.8$, top-$k$ $20$, presence penalty $1.5$, and up to $4{,}096$ tokens, reporting average accuracy across eight fixed seeds (avg@8; $122{,}768$ responses per model).
HallusionBench reports the mean of qAcc, fAcc, and aAcc following its evaluation suite, and WeMath summarizes overall performance as the mean of its strict and loose accuracy metrics; group averages and gains in all main-paper and supplementary tables are computed from unrounded benchmark scores before rounding to one decimal place.
Rule-based deterministic parsing is applied first, supplemented by a local text-only Qwen3-VL-8B-Instruct extractor (greedy decoding, up to $256$ tokens) whenever free-form mathematical equivalence checking is required.

\subsection{Optimization and Baseline Adaptations}
\label{sec:supp_training}

\noindent\textbf{Optimization, Lexical Filter, and Storage Footprint.}
In the primary setting (Qwen3-VL-8B-Instruct $\rightarrow$ Qwen3-VL-2B-Instruct~\cite{qwen3vl}) and teacher-scaling runs (4B and 32B teachers in Table~\ref{tab:scaling}), all student parameters---including the vision encoder, projector, and language backbone---are trained under PyTorch FSDP (\texttt{FULL\_SHARD}) with \texttt{float32} master parameters and AdamW moments, \texttt{bfloat16} forward passes, and \texttt{float32} gradient reduction.
\method trains on the $2{,}101$ unlabeled Geometry3K inputs for $E=3$ epochs ($396$ steps at global batch size $16$) using AdamW~\cite{loshchilov2019adamw} ($\beta=(0.9,0.999)$, weight decay $0.01$, gradient clipping $1.0$, peak learning rate $10^{-6}$, $19$ warm-up steps, and cosine decay to zero), normalizing the batch loss by the number of real response tokens (including EOS and excluding prompt, image, and padding tokens).
Stage~I samples one rollout per input at temperature $0.7$ and top-$p$ $0.95$ up to $4{,}096$ tokens; the lexical filter $\mathcal{V}_{\text{lex}}$ retains tokens containing letters or digits while excluding special/control tokens, punctuation, and the case-insensitive function words \{\texttt{a}, \texttt{an}, \texttt{the}, \texttt{we}, \texttt{to}\}.
Aspect-ratio-preserving resizing with pixel-area bounds $[262{,}144,\,4{,}194{,}304]$ precedes the native Qwen3-VL image processor.
Across the $151{,}669$ valid vocabulary IDs (excluding padded LM-head entries), caching dense logits for $5.58$\,M tokens would require hundreds of gigabytes to over a terabyte ($\sim\!846$\,GB at 8-bit or $\sim\!1.69$\,TB in uncompressed 16-bit precision), whereas \method's sparse cache totals under $30$\,MB in compact binary storage (with only $\sim\!5.4$\,MB for the six-event targets; exported as uncompressed per-example JSON in our reference scripts for readability).

\vspace{1mm}
\noindent\textbf{Baseline Implementations.}
All internal ablations (Table~\ref{tab:ablation}), sensitivity sweeps, and baselines without dedicated optimizer prescriptions---namely (1) \emph{CoT-SFT} (cross-entropy on one teacher CoT response per input), (2) \emph{Off-policy KD} (token-level forward KL on four teacher responses per input), and (3) \emph{Standard OPD}~\cite{lu2025onpolicy} ($n\in\{1,4\}$ online student rollouts per input in each epoch under uniform reverse KL)---use the exact AdamW parameters ($\beta=(0.9,0.999)$, weight decay $0.01$) and schedule of \method.
Baselines whose original papers specify dedicated optimizer hyper-parameters retain their paper-reported AdamW settings under the same $2{,}101$ inputs, global batch size ($16$), peak learning rate ($10^{-6}$), warm-up, and cosine decay:
(4) \emph{VA-OPD}~\cite{liu2026vaopd} ($\beta_2=0.95$, weight decay $0.1$) generates online rollouts alongside normal and image-perturbed teacher passes;
(5) \emph{DistiLLM-2}~\cite{ko2025distillm2} pairs cached teacher responses with per-epoch student rollout refreshes under its skew-KL objective; and
(6) \emph{Lightning OPD}~\cite{wu2026lightningopd} follows its two-stage protocol of three teacher CoT-SFT warm-up epochs ($9.52$\,M positions) followed by three offline single-rollout reverse-KL distillation epochs ($13.79$\,M positions).

%=========================================================================
\section{Additional Results and Diagnostics}
\label{sec:supp_results}

\subsection{Compute and Token Volume Breakdown}
\label{sec:supp_tokens}

\begin{figure}[t]
  \centering
  \includegraphics[width=\linewidth]{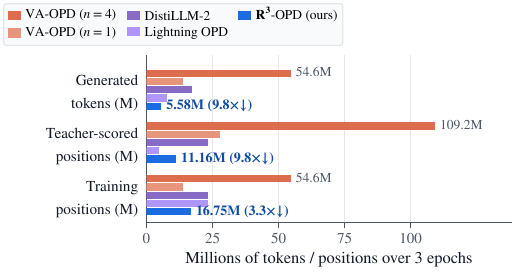}
  \caption{\textbf{Three-epoch compute volume breakdown} across generated tokens, teacher-scored positions, and student training positions (Qwen3-VL-8B $\rightarrow$ Qwen3-VL-2B). Reduction factors compare \method against $n=4$ VA-OPD.}
  \label{fig:supp_tokens}
\end{figure}

\begin{table*}[t]
\centering
\caption{\textbf{Full numeric breakdown of training efficiency and token volume} (Qwen3-VL-8B $\rightarrow$ Qwen3-VL-2B on NVIDIA H20 GPUs). Generated tokens count responses produced for training; teacher-scored and student training positions are summed over three distillation epochs (for two-stage Lightning OPD, counts and GPU hours include both its three-epoch CoT-SFT warm-up and three-epoch OPD stage).}
\label{tab:supp_efficiency}
\small
\setlength{\tabcolsep}{7.2pt}
\resizebox{\textwidth}{!}{
\begin{tabular}{l c cccc cc}
\toprule
\textbf{Method} & \textbf{Rollouts / Input} & \textbf{Generated Tokens (M)} & \textbf{Teacher-Scored Pos.\ (M)} & \textbf{Student Training Pos.\ (M)} & \textbf{GPU\,h} & \textbf{Cost} & \cellcolor{avggray}\textbf{10-Bench Avg.\ (\%)} \\
\midrule
CoT-SFT & 0 (teacher) & 3.17 & 0.00 & 9.52 & 12.37 & 1.2$\times$ & \cellcolor{avggray}56.1 \\
Off-policy KD & 0 (teacher) & 12.54 & 37.61 & 37.61 & 27.52 & 2.7$\times$ & \cellcolor{avggray}56.4 \\
\midrule
Standard OPD ($n=4$) & 12 & 54.56 & 54.56 & 54.56 & 109.95 & 10.9$\times$ & \cellcolor{avggray}56.5 \\
Standard OPD ($n=1$) & 3 & 13.87 & 13.87 & 13.87 & 46.40 & 4.6$\times$ & \cellcolor{avggray}56.1 \\
VA-OPD ($n=4$) & 12 & 54.58 & 109.16 & 54.58 & 115.74 & 11.5$\times$ & \cellcolor{avggray}57.2 \\
VA-OPD ($n=1$) & 3 & 13.98 & 27.97 & 13.98 & 49.23 & 4.9$\times$ & \cellcolor{avggray}56.6 \\
\midrule
DistiLLM-2 ($n=1$) & 3 & 17.15 & 23.42 & 23.42 & 40.20 & 4.0$\times$ & \cellcolor{avggray}56.9 \\
Lightning OPD ($n=1$) & 1 (+ SFT) & 7.77 & 4.60 & 23.31 & 20.85 & 2.1$\times$ & \cellcolor{avggray}57.2 \\
\midrule
\textbf{\method (ours)} & \textbf{1} & \textbf{5.58} & 11.16 & 16.75 & \textbf{10.10} & \textbf{1.0$\times$} & \cellcolor{bestgreen}\textbf{60.1} \\
\bottomrule
\end{tabular}
}
\end{table*}

Fig.~\ref{fig:supp_tokens} and Table~\ref{tab:supp_efficiency} report the exact rollout counts, generated token volumes, teacher-scored positions, and student update positions on H20 GPUs, complementing Sec.~\ref{sec:exp_efficiency}.
Autoregressive rollout generation dominates online OPD wall-clock cost: $n=4$ VA-OPD generates $54.58$\,M student tokens across twelve online rollouts per input and evaluates the teacher across $109.16$\,M token positions ($115.74$\,GPU\,h).
Even when online OPD is reduced to $n=1$, regenerating one rollout every epoch still produces $13.98$\,M tokens and consumes $49.23$\,GPU\,h ($4.9\times$ slower than \method) while dropping 10-benchmark accuracy to $56.6\%$.
Text-oriented offline adaptations reduce online sampling yet pay extra overhead for three epochs of teacher CoT warm-up ($3.17$\,M generated teacher tokens and $9.52$\,M SFT positions in Lightning OPD, plus $13.79$\,M OPD positions) or per-epoch trajectory refreshes (DistiLLM-2).
By contrast, \method samples $5.58$\,M student tokens once ($9.8\times$ fewer than $n=4$ VA-OPD), performs two batched prefill-only teacher passes totaling $11.16$\,M positions ($9.8\times$ fewer), and finishes three offline student epochs over $16.75$\,M positions in $0.68$\,GPU\,h ($10.10$\,GPU\,h end-to-end) while reaching $60.1\%$ average accuracy.

\subsection{Token-Level Mechanism Diagnostics}
\label{sec:supp_diagnostics}

\begin{figure*}[t]
  \centering
  \includegraphics[width=\textwidth]{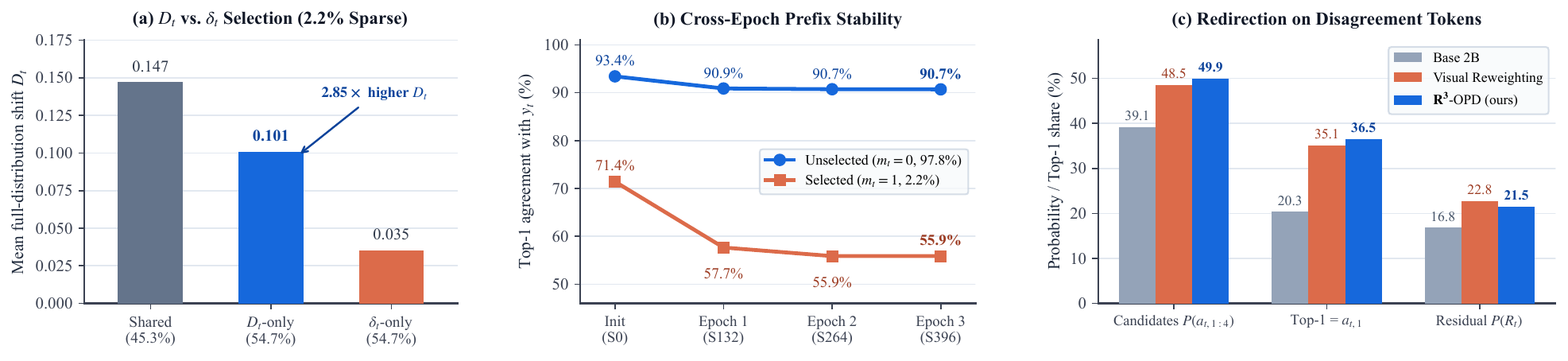}
  \caption{\textbf{Token-level mechanism diagnostics of \method.} \textbf{(a)} Comparing full-distribution TV selection ($D_t$) against single-token shift ($\delta_t$) at the same adaptive budget ($123{,}042$ positions; $2.20\%$ of cached tokens): $54.7\%$ of positions differ, and $D_t$-only positions exhibit $2.85\times$ higher mean distribution shift. \textbf{(b)} Student Top-1 agreement with cached token $y_t$ across offline epochs: unselected routine tokens ($m_t=0$) stay above $90.7\%$, whereas updates concentrate on selected visual forks ($m_t=1$). \textbf{(c)} Student probability mass and Top-1 adoption on $65{,}337$ teacher-disagreement positions ($\tilde{\pi}_\phi(a_{t,1})>\tilde{\pi}_\phi(y_t)$) under a matched training recipe.}
  \label{fig:supp_mechanism}
\end{figure*}

\begin{table}[t]
\centering
\caption{\textbf{Cache sparsity and position selection statistics} across all $2{,}101$ cached Geometry3K training rollouts of \method.}
\label{tab:supp_sparsity}
\small
\setlength{\tabcolsep}{4.8pt}
\resizebox{\linewidth}{!}{
\begin{tabular}{lr}
\toprule
\textbf{Cache / Selection Statistic} & \textbf{Value} \\
\midrule
Cached student responses ($|\mathcal{D}|$) & 2,101 \\
Total response tokens ($\sum_i |y^{(i)}|$) & 5,582,220 \\
Mean response length (tokens / response) & 2,656.9 \\
Eligible lexical tokens ($y_t\in\mathcal{V}_{\text{lex}}$) & 3,037,350 (54.41\%) \\
Selected visual positions ($\sum_i k^{(i)}$, $m_t=1$) & 123,042 \\
Mean adaptive budget $k$ (positions / response) & 58.6 \\
Selected share (micro / macro average) & \textbf{2.20\%} / \textbf{2.90\%} \\
Selected share among lexical tokens & 4.05\% \\
Non-overlap: $D_t$ vs.\ $\delta_t$ ($67{,}343 / 123{,}042$) & \textbf{54.73\%} \\
\bottomrule
\end{tabular}
}
\end{table}

\noindent\textbf{Cache Sparsity and Why Full-Distribution $D_t$ Matters.}
Table~\ref{tab:supp_sparsity} and Fig.~\ref{fig:supp_mechanism}a quantify the sparsity and localization behavior of Reread across all $2{,}101$ cached Geometry3K rollouts ($5{,}582{,}220$ tokens, averaging $2{,}656.9$ tokens per response).
Lexical filtering retains $3{,}037{,}350$ content tokens ($54.41\%$ token-weighted; $53.40\%$ averaged per response).
Setting $\tau=0.1$\,nat on $|\delta_t|$ yields an average adaptive budget of $k=58.6$ positions per response, selecting $123{,}042$ positions in total---just $2.20\%$ of all cached tokens ($2.90\%$ per-response macro average, or $4.05\%$ of lexical tokens).
Crucially, ranking lexical tokens by full-distribution TV shift $D_t$ under the same per-response budget $k$ selects a substantially different set from ranking by single-token shift $|\delta_t|$: only $55{,}699$ positions ($45.27\%$) overlap, while $67{,}343$ positions ($54.73\%$) are distinct.
Positions uniquely captured by $D_t$ carry a mean TV shift of $0.101$, which is $2.85\times$ larger than the $0.035$ mean TV of $\delta_t$-only positions (where small log-probability fluctuations on low-probability $y_t$ inflate $|\delta_t|$ without meaningful candidate reordering), directly explaining the $+0.9$-point advantage of full-distribution selection over token-shift selection in Table~\ref{tab:ablation}.

\vspace{1mm}
\noindent\textbf{Cross-Epoch Prefix Stability on the Fixed Cache.}
A central concern for multi-epoch offline OPD is whether training on a single initial rollout causes severe off-policy drift on routine reasoning tokens.
Evaluating student checkpoints on the fixed cached prefixes at initialization (Step~0) and at the end of Epochs~1, 2, and 3 (Steps~132, 264, and 396), Fig.~\ref{fig:supp_mechanism}b tracks the fraction of positions where the student's argmax prediction matches the cached token $y_t$.
Across the $5{,}459{,}178$ unselected routine positions ($m_t=0$), Top-1 agreement with $y_t$ starts at $93.43\%$ and remains highly stable at $90.89\%$, $90.74\%$, and $90.71\%$ across Epochs~1--3.
Conversely, on the $123{,}042$ selected visual positions ($m_t=1$), agreement with $y_t$ drops sharply from $71.44\%$ to $57.68\%$ (Epoch~1) and stabilizes at $55.89\%$ and $55.88\%$ (Epochs~2--3), confirming that policy updates remain concentrated on sparse visual forks while preserving routine prefix compatibility across all three epochs.

\begin{table*}[t]
\centering
\caption{\textbf{Student probability mass flow and Top-1 candidate adoption} at Reread-selected positions under a matched training recipe (comparing Base 2B, Visual Reweighting, and \method on the exact same $D_t$ positions and cached rollouts; \%).}
\label{tab:supp_probflow}
\small
\renewcommand{\arraystretch}{0.96}
\setlength{\tabcolsep}{6.2pt}
\resizebox{\textwidth}{!}{
\begin{tabular}{ll cccc c}
\toprule
\textbf{Diagnostic Subset} & \textbf{Model} & \textbf{Cached $P(y_t)$} & \textbf{Top Alt.\ $P(a_{t,1})$} & \textbf{Four Alts.\ $P(a_{t,1:4})$} & \textbf{Residual $P(R_t)$} & \cellcolor{avggray}\textbf{Top-1 $=a_{t,1}$ (\%)} \\
\midrule
\multirow{3}{*}{\makecell[l]{All teacher disagreements\\$\tilde{\pi}_\phi(a_{t,1})>\tilde{\pi}_\phi(y_t)$ ($65{,}337$ pos.)}}
 & Base (Qwen3-VL-2B) & 44.04 & 18.94 & 39.13 & 16.82 & \cellcolor{avggray}20.35 \\
 & Visual Reweighting & 28.72 & 24.79 & 48.48 & 22.80 & \cellcolor{avggray}35.10 \\
 & \textbf{\method (ours)} & \textbf{28.59} & \textbf{25.98} & \textbf{49.91} & \textbf{21.50} & \cellcolor{bestgreen}\textbf{36.54} \\
\midrule
\multirow{3}{*}{\makecell[l]{Strict pre-training disagreements\\Base Top-1 $=y_t$ \& $\tilde{\pi}_\phi(a_{t,1})>\tilde{\pi}_\phi(y_t)$ ($38{,}661$ pos.)}}
 & Base (Qwen3-VL-2B) & 61.16 & 12.38 & 26.32 & 12.52 & \cellcolor{avggray}0.00 \\
 & Visual Reweighting & 37.61 & 22.51 & 43.05 & 19.35 & \cellcolor{avggray}26.98 \\
 & \textbf{\method (ours)} & \textbf{37.20} & \textbf{23.86} & \textbf{44.60} & \textbf{18.21} & \cellcolor{bestgreen}\textbf{28.40} \\
\bottomrule
\end{tabular}
}
\end{table*}

\vspace{1mm}
\noindent\textbf{Probability Mass Allocation vs.\ Scalar Reweighting.}
Table~\ref{tab:supp_probflow} and Fig.~\ref{fig:supp_mechanism}c examine how student probability mass shifts at selected positions where the rereading teacher prefers $a_{t,1}$ over $y_t$ ($65{,}337$ positions), as well as the stricter subset where the base student initially ranked $y_t$ first ($38{,}661$ positions), evaluated under a strictly matched training recipe.
As both Visual Reweighting and \method suppress the overestimated cached token $y_t$ to nearly identical levels ($28.72\%$ vs.\ $28.59\%$ overall; $37.61\%$ vs.\ $37.20\%$ on the strict subset), probability mass increases across both the top candidates and the residual bucket $R_t$ relative to the base model ($16.82\%\rightarrow22.80\%$ and $21.50\%$).
Crucially, compared with Visual Reweighting under the same $y_t$ suppression, explicit six-event supervision concentrates $+1.43$ percentage points more mass onto the four teacher candidates ($49.91\%$ vs.\ $48.48\%$, including $+1.19$ points on $a_{t,1}$) rather than $R_t$ ($21.50\%$ vs.\ $22.80\%$), while raising Top-1 adoption of $a_{t,1}$ from $35.10\%$ to $36.54\%$ ($+1.44$ points) overall and from $26.98\%$ to $28.40\%$ ($+1.42$ points; $0.00\%$ in Base) on the strict pre-training disagreement subset.

\subsection{Hyper-parameter Sensitivity Sweeps}
\label{sec:supp_hyper}

\begin{figure*}[t]
  \centering
  \includegraphics[width=0.96\textwidth]{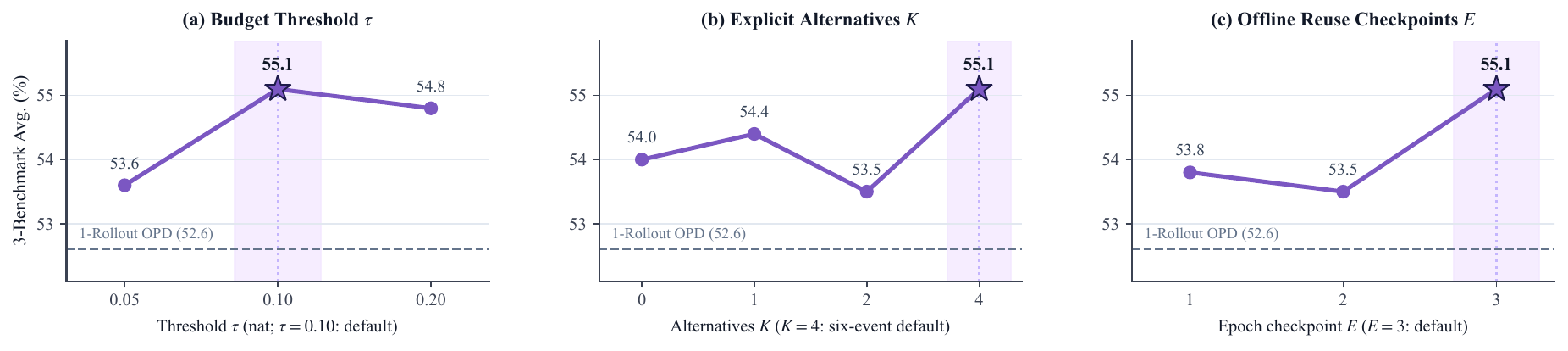}
  \caption{\textbf{Hyper-parameter sensitivity sweeps} over \textbf{(a)} budget threshold $\tau$, \textbf{(b)} explicit candidate count $K$, and \textbf{(c)} epoch checkpoints $E$ across MathVista, WeMath, and MathVerse (stars mark default $\tau=0.10$, $K=4$, $E=3$; dashed lines show One-Rollout OPD [1-Rollout OPD] at $52.6\%$).}
  \label{fig:supp_hyper}
\end{figure*}

\begin{table*}[t]
\centering
\caption{\textbf{Numeric sensitivity across $\lambda$, $\tau$, $K$, and $E$} on MathVista, WeMath, and MathVerse (accuracy, \%). Each of $\lambda$, $\tau$, and $K$ varies independently from the default ($\lambda=1$, $\tau=0.10$\,nat, $K=4$, $E=3$); $E\in\{1,2,3\}$ evaluates Epoch~1--3 checkpoints along the default cosine schedule.}
\label{tab:supp_hyper}
\small
\renewcommand{\arraystretch}{0.95}
\setlength{\tabcolsep}{4.6pt}
\resizebox{\textwidth}{!}{
\begin{tabular}{l cccc @{\hspace{14pt}} l cccc}
\toprule
\textbf{Setting (Baselines, $\lambda$, $E$)} & \textbf{MathVista} & \textbf{WeMath} & \textbf{MathVerse} & \cellcolor{avggray}\textbf{3-Bench} &
\textbf{Setting ($\tau$ and $K$ Sweeps)} & \textbf{MathVista} & \textbf{WeMath} & \textbf{MathVerse} & \cellcolor{avggray}\textbf{3-Bench} \\
\cmidrule(r{14pt}){1-5} \cmidrule(l{2pt}){6-10}
\multicolumn{5}{l}{\textit{Reference Baselines (3-benchmark subset)}} & \multicolumn{5}{l}{\textit{Rereading Budget Threshold $\tau$ ($K=4,\,E=3$)}} \\
VA-OPD ($n=4$) & 65.4 & 42.8 & 43.9 & \cellcolor{avggray}50.7 & $\tau=0.05$\,nat & 65.6 & 46.9 & \textbf{48.4} & \cellcolor{avggray}53.6 \\
One-Rollout OPD & 65.0 & 46.9 & 46.0 & \cellcolor{avggray}52.6 & \textbf{$\tau=0.10$\,nat (default)} & \textbf{67.5} & 49.8 & 48.1 & \cellcolor{bestgreen}\textbf{55.1} \\
\cmidrule(r{14pt}){1-5}
\multicolumn{5}{l}{\textit{Redirection Loss Weight $\lambda$ ($\tau=0.10,\,K=4$)}} & $\tau=0.20$\,nat & 66.4 & \textbf{50.0} & 47.9 & \cellcolor{avggray}54.8 \\
\cmidrule(l{2pt}){6-10}
$\lambda=0.25$ & 66.0 & 47.8 & 47.6 & \cellcolor{avggray}53.8 & \multicolumn{5}{l}{\textit{Explicit Candidate Count $K$ ($\tau=0.10,\,E=3$)}} \\
$\lambda=0.5$ & 66.7 & 49.3 & 47.9 & \cellcolor{avggray}54.6 & $K=0$ (two-event) & 65.8 & 48.9 & 47.3 & \cellcolor{avggray}54.0 \\
\textbf{$\lambda=1.0$ (default)} & \textbf{67.5} & \textbf{49.8} & \textbf{48.1} & \cellcolor{bestgreen}\textbf{55.1} & $K=1$ (three-event) & 66.8 & 47.7 & \textbf{48.8} & \cellcolor{avggray}54.4 \\
$\lambda=2.0$ & 66.8 & \textbf{49.8} & 47.9 & \cellcolor{avggray}54.8 & $K=2$ (four-event) & 67.2 & 45.9 & 47.4 & \cellcolor{avggray}53.5 \\
$\lambda=4.0$ & 66.1 & 48.6 & 47.8 & \cellcolor{avggray}54.2 & \textbf{$K=4$ (six-event, default)} & \textbf{67.5} & \textbf{49.8} & 48.1 & \cellcolor{bestgreen}\textbf{55.1} \\
\cmidrule(r{14pt}){1-5} \cmidrule(l{2pt}){6-10}
\multicolumn{5}{l}{\textit{Epoch Checkpoints $E$ (along default 3-epoch schedule)}} & \multicolumn{5}{l}{\textit{Per-Response Cache Footprint ($m_t=1$, $58.6$ pos./resp.)}} \\
$E=1$ (Step 132) & 65.8 & 48.6 & 47.1 & \cellcolor{avggray}53.8 & $K=0$ (two-event) & \multicolumn{4}{c}{1 ID + 2 log-probs ($0.7$\,KB / resp.)} \\
$E=2$ (Step 264) & 65.9 & 47.5 & 47.2 & \cellcolor{avggray}53.5 & $K=2$ (four-event) & \multicolumn{4}{c}{3 IDs + 4 log-probs ($1.6$\,KB / resp.)} \\
\textbf{$E=3$ (Step 396, default)} & \textbf{67.5} & \textbf{49.8} & \textbf{48.1} & \cellcolor{bestgreen}\textbf{55.1} & \textbf{$K=4$ (six-event, default)} & \multicolumn{4}{c}{\textbf{5 IDs + 6 log-probs ($2.6$\,KB / resp.)}} \\
\bottomrule
\end{tabular}
}
\end{table*}

Fig.~\ref{fig:supp_hyper} and Table~\ref{tab:supp_hyper} extend Sec.~\ref{sec:exp_hyper} across MathVista, WeMath, and MathVerse (note that the 3-benchmark baseline averages here---$50.7\%$ for VA-OPD and $52.6\%$ for One-Rollout OPD---are computed over this three-dataset subset rather than the five-dataset math suite in Tables~\ref{tab:main}--\ref{tab:ablation}):
(1) \emph{Threshold $\tau$}: a loose threshold ($\tau=0.05$) admits low-shift routine tokens and lowers the 3-benchmark average to $53.6\%$, whereas $\tau=0.20$ maintains $54.8\%$ ($50.0\%$ on WeMath) while missing moderate shifts on MathVista; $\tau=0.10$ achieves the best balance ($55.1\%$).
(2) \emph{Candidate count $K$} (distinct from the per-response budget $k$): while MathVista improves monotonically from $K=0$ ($65.8\%$) through $K=1,2$ ($66.8\%,67.2\%$) to $K=4$ ($67.5\%$), the 3-benchmark average is non-monotonic at small $K$ ($54.0\%,54.4\%,53.5\%$ for $K=0,1,2$) due to sensitivity on WeMath when separating only one or two alternatives from $R_t$; expanding to $K=4$ (six events) achieves the strongest accuracy on MathVista ($67.5\%$), WeMath ($49.8\%$), and the 3-benchmark average ($55.1\%$).
(3) \emph{Epoch checkpoints $E$}: along the default three-epoch cosine trajectory (Steps~132, 264, and 396, matching Fig.~\ref{fig:supp_mechanism}b), the 3-benchmark average is slightly non-monotonic mid-schedule ($53.8\%$ at $E=1$ and $53.5\%$ at $E=2$, reflecting a temporary dip on WeMath while the learning rate is still decaying) before reaching the highest score on every benchmark at the converged endpoint $E=3$ ($55.1\%$, under $0.7$\,GPU\,h).

%=========================================================================
\section{Complete Qualitative Case Studies}
\label{sec:supp_cases}

Tables~\ref{tab:supp_case_mathvista} and~\ref{tab:supp_case_wemath} show the verbatim prompts and complete natural-EOS responses for Fig.~\ref{fig:cases} (Sec.~\ref{sec:exp_hyper}) under identical evaluation decoding and matched training recipes (neither image overlaps with Geometry3K training diagrams).
In Table~\ref{tab:supp_case_mathvista} (MathVista ID~708; One-Rollout OPD also predicts \texttt{(C) 9/5}), Visual Reweighting derives $h_1=\frac{6}{5}$ yet mistakes $P\text{--}AB$ for $AB\text{--}CD$ (\texttt{(A) 6/5}), whereas \method computes $3-\frac{6}{5}=\frac{9}{5}$ (\texttt{C}).
In Table~\ref{tab:supp_case_wemath} (WeMath ID~\texttt{2steps\_24}; One-Rollout OPD fails with \texttt{D}), both models read all book colors on desks~\textcircled{\scriptsize 1} and~\textcircled{\scriptsize 2}, but Visual Reweighting assumes Lucy walks left-to-right toward desk~\textcircled{\scriptsize 2} (\texttt{D. Yellow}), whereas \method selects desk~\textcircled{\scriptsize 1} in front of Lucy and outputs \texttt{C. Blue}, suggesting transfer from geometry distillation to spatial-reference reasoning.
Across both examples, scalar reweighting maintains fluent algebraic and descriptive syntax yet errs precisely at the visual-correspondence fork---conflating adjacent vertical segments in Table~\ref{tab:supp_case_mathvista} and reversing ego-centric desk orientation in Table~\ref{tab:supp_case_wemath}---whereas explicit six-event candidate supervision resolves the grounded relation without altering test-time decoding cost.

\makeatletter
\setlength{\@fptop}{0pt}
\setlength{\@fpsep}{14pt}
\setlength{\@fpbot}{0pt plus 1fil}
\setlength{\@dblfptop}{0pt}
\setlength{\@dblfpsep}{16pt}
\setlength{\@dblfpbot}{0pt plus 1fil}
\makeatother

\definecolor{errbg}{HTML}{FFF5F5}
\definecolor{okbg}{HTML}{F2FBF4}
\definecolor{errtxt}{HTML}{B91C1C}
\definecolor{oktxt}{HTML}{15803D}

\begin{table*}[t]
\centering
\caption{\textbf{Complete verbatim responses on MathVista} (testmini ID~708; geometric segment correspondence, corresponding to Fig.~\ref{fig:cases}a). Red and green highlights mark the decisive segment-assignment steps.}
\label{tab:supp_case_mathvista}
\footnotesize
\setlength{\tabcolsep}{6.8pt}
\renewcommand{\arraystretch}{1.22}
\begin{tabular}{p{0.471\textwidth} p{0.471\textwidth}}
\toprule
\multicolumn{2}{p{0.962\textwidth}}{\textbf{Benchmark \& ID:} MathVista (\texttt{testmini}, ID~708) \hfill \textbf{Ground Truth:} \texttt{(C) 9/5}} \\
\multicolumn{2}{p{0.962\textwidth}}{\textbf{Question:} As shown in the figure, the light source $P$ is directly above the crossbar $AB$, the shadow of $AB$ under the light is $CD$, $AB \parallel CD$, $AB = 2.0$, $CD = 5.0$, the distance between point $P$ and $CD$ is $3.0$, then the distance between $AB$ and $CD$ is (). \quad \texttt{(A) 6/5 \ \ (B) 7/6 \ \ (C) 9/5 \ \ (D) 15/2}} \\
\midrule
\cellcolor{errbg}\textbf{Visual Reweighting} \hfill \textcolor{errtxt}{\textbf{Prediction: A (\texttt{6/5}) $\times$}} &
\cellcolor{okbg}\textbf{\method (ours)} \hfill \textcolor{oktxt}{\textbf{Prediction: C (\texttt{9/5}) $\checkmark$}} \\
\midrule
We are given a light source $P$ above a crossbar $AB$, casting a shadow $CD$ such that $AB$ is parallel to $CD$. The distance from $P$ to the ground ($CD$) is $3.0$ units. We are also given $AB = 2.0$ and $CD = 5.0$.\par\smallskip
Since $AB \parallel CD$, and the light source $P$ is directly above $AB$ (as indicated by the hint), this forms similar triangles. Specifically, triangle $PAB$ is similar to triangle $PCD$ because they share angle at $P$ and have corresponding angles due to parallel lines (corresponding angles).\par\smallskip
In similar triangles, the ratio of corresponding sides is equal. So, we can write: $PA / PC = AB / CD$.\par\smallskip
However, we don't know $PA$ or $PC$. But note: since the light is coming from point $P$, and $AB$ is on the same plane as the shadow $CD$, the distances from $P$ to $AB$ and from $P$ to $CD$ are the heights. Let's denote:\par\smallskip
\textcolor{errtxt}{\textbf{Let $h_1$ be the distance from $P$ to $AB$ (this is what we need to find).}} Let $h_2$ be the distance from $P$ to $CD$ (given as $3.0$).\par\smallskip
Because the light is direct and the triangles are similar, the ratio of the heights should be equal to the ratio of the bases: $h_1 / h_2 = AB / CD$. So, $h_1 / 3.0 = 2.0 / 5.0$.\par\smallskip
Solving for $h_1$: $h_1 = 3.0 \times (2.0 / 5.0) = 6.0 / 5.0 = 1.2$.\par\smallskip
\textcolor{errtxt}{\textbf{Therefore, the distance between $AB$ and $CD$ is $1.2$, which is $6/5$.}}\par\smallskip
The correct option is (A).\par
\texttt{Answer: A}
&
We are given a triangle $PCD$ with a crossbar $AB$ parallel to the base $CD$. The light source is at point $P$, and the shadow of $AB$ is $CD$. Since $AB$ is parallel to $CD$, this forms a similar triangle setup.\par\smallskip
Let's denote: Let $h$ be the distance from $P$ to $CD$ (the height of the big triangle). Let $h_1$ be the distance from $P$ to $AB$ (the height of the smaller triangle above $AB$). Given: $h = 3.0$, $AB = 2.0$, $CD = 5.0$.\par\smallskip
Since $AB$ is parallel to $CD$, triangles $PAC$ and $PDC$ are similar (or more precisely, triangles $PAB$ and $PCD$ are similar because they share angle at $P$ and have corresponding angles due to parallel lines). The ratio of similarity between the two triangles is equal to the ratio of their corresponding heights. So,
$\frac{\text{height of small triangle}}{\text{height of large triangle}} = \frac{AB}{CD}$,
$\frac{h_1}{h} = \frac{AB}{CD} = \frac{2}{5}$.\par\smallskip
Solving for $h_1$: $h_1 = \frac{2}{5} \times 3 = \frac{6}{5}$.\par\smallskip
\textcolor{oktxt}{\textbf{This $h_1$ is the distance from $P$ to $AB$. The question asks for the distance between $AB$ and $CD$, which is the total height $h$ minus the height from $P$ to $AB$:}}
$\text{Distance between } AB \text{ and } CD = h - h_1 = 3 - \frac{6}{5} = \frac{15}{5} - \frac{6}{5} = \frac{9}{5}$.\par\smallskip
Thus, the answer is $\frac{9}{5}$. Correct option: C\par
\texttt{Answer: C} \\
\bottomrule
\end{tabular}
\end{table*}

\begin{table*}[t]
\centering
\caption{\textbf{Complete verbatim responses on WeMath} (testmini ID~\texttt{2steps\_24}; character-relative spatial perspective and attribute grounding, corresponding to Fig.~\ref{fig:cases}b). Red and green highlights mark the decisive facing-direction and desk-selection steps.}
\label{tab:supp_case_wemath}
\footnotesize
\setlength{\tabcolsep}{6.8pt}
\renewcommand{\arraystretch}{1.22}
\begin{tabular}{p{0.471\textwidth} p{0.471\textwidth}}
\toprule
\multicolumn{2}{p{0.962\textwidth}}{\textbf{Benchmark \& ID:} WeMath (\texttt{testmini}, ID~\texttt{2steps\_24} / \texttt{2steps\_multi}) \hfill \textbf{Ground Truth:} \texttt{C. Blue}} \\
\multicolumn{2}{p{0.962\textwidth}}{\textbf{Question:} As shown in the diagram, the color of the book at the bottom of the desk in front of Lucy is ( ) \quad \texttt{A. Red; \ B. Green; \ C. Blue; \ D. Yellow; \ E. No correct answer}} \\
\midrule
\cellcolor{errbg}\textbf{Visual Reweighting} \hfill \textcolor{errtxt}{\textbf{Prediction: D (\texttt{Yellow}) $\times$}} &
\cellcolor{okbg}\textbf{\method (ours)} \hfill \textcolor{oktxt}{\textbf{Prediction: C (\texttt{Blue}) $\checkmark$}} \\
\midrule
\texttt{<Thought process>:} The question asks for the color of the book at the bottom of the desk in front of Lucy. Looking at the diagram, we see two desks, one on the left labeled \textcircled{\scriptsize 1} and one on the right labeled \textcircled{\scriptsize 2}. In scene \textcircled{\scriptsize 1}, there is a stack of books on the left desk, with colors from top to bottom: green, red, blue. In scene \textcircled{\scriptsize 2}, there is a stack of books on the right desk, with colors from top to bottom: red, green, yellow. \textcolor{errtxt}{\textbf{The girl (Lucy) is between them, walking from left to right. Since the question specifically refers to ``the desk in front of Lucy'', it's implied that the desk directly facing her is the one on the right side (scene \textcircled{\scriptsize 2}). On this desk, the bottom book is yellow.}} Therefore, the correct answer is D.\par\smallskip
\texttt{<Answer>: D}
&
\texttt{<Thought process>:} Looking at the diagram, we need to determine the color of the bottom book in the stack on the desk in front of Lucy. In scene \textcircled{\scriptsize 1}, the desk in front of Lucy has a stack of books with colors from top to bottom: green, red, and blue. The bottom book is blue. In scene \textcircled{\scriptsize 2}, the desk behind Lucy has a stack with colors: red, green, and yellow. The question asks for the color of the book at the bottom of the desk \emph{in front} of Lucy. \textcolor{oktxt}{\textbf{Since Lucy is standing between the two desks, the desk in front of her is the one labeled \textcircled{\scriptsize 1}. Therefore, the bottom book on that desk is blue.}}\par\smallskip
The correct answer is C. Blue.\par\smallskip
\texttt{<Answer>: C} \\
\bottomrule
\end{tabular}
\end{table*}

\end{sloppypar}
\end{document}